\documentclass[10pt]{ieeeconf}

\usepackage{bm} 
\usepackage{siunitx}
\usepackage{multirow}
\robustify\bfseries
\usepackage{booktabs}
\usepackage{supertabular}

\makeatletter
\@ifpackagelater{supertabular}{2025/06/25}{}{%
  \ifcsname @startpbox@action\endcsname
    \AddToHook{cmd/x@supertabular/before}{%
      \let\supp@saved@startpbox@action\@startpbox@action
    }
    \AddToHook{cmd/x@supertabular/after}{%
      \let\@startpbox@action\@startpbox
    }
    \AddToHook{cmd/ST@restore/after}{%
      \let\@startpbox@action\supp@saved@startpbox@action
    }
  \fi
}
\makeatother

\usepackage{tabularx}
\usepackage{placeins}
\usepackage{needspace}
\usepackage{stfloats}

\usepackage[capitalize,nameinlink]{cleveref}
\crefname{equation}{}{}
\Crefname{equation}{Equation}{Equations}

\title{Semantic-ATDOM: Open-Vocabulary Semantic Active TDOM Generation from UAV Imagery}

\addauthor{Wanyun Li\texorpdfstring{\textsuperscript{1,*}}{}}{}
\addauthor{Zipeng Xu\texorpdfstring{\textsuperscript{1,*}}{}}{}
\addauthor{Yiwei Xu\texorpdfstring{\textsuperscript{1}}{}}{}
\addauthor{Shiquan Liu\texorpdfstring{\textsuperscript{1}}{}}{}
\addauthorbreak{Yifei Yu\texorpdfstring{\textsuperscript{1}}{}}{}
\addauthor{Tengfei Wang\texorpdfstring{\textsuperscript{1}}{}}{}
\addauthor{Zongqian Zhan\texorpdfstring{\textsuperscript{1}}{}}{}
\addauthor{Xin Wang\texorpdfstring{\textsuperscript{1,\dag}}{}}{}

\addaffiliation{1}{School of Geodesy and Geomatics, Wuhan University, Wuhan, 430079, China}
\addaffiliationbreak{corr}{}{\textsuperscript{*}Equal contribution.\quad\textsuperscript{\dag}Corresponding author.}

\makeatletter
\providecommand{\bstctlcite}{%
  \@ifnextchar[{\@bstctlcite}{\@bstctlcite[@auxout]}%
}
\def\@bstctlcite[#1]#2{%
  \@bsphack
  \@for\@citeb:=#2\do{%
    \edef\@citeb{\expandafter\@firstofone\@citeb}%
    \if@filesw
      \immediate\write\csname #1\endcsname{%
        \string\citation{\@citeb}%
      }%
    \fi
  }%
  \@esphack
}
\makeatother

\begin{document}
\bstctlcite{shortnames}
\maketitle

\begin{abstract}
Near real-time semantic TDOM (True Digital Orthophoto Map) generation from UAV imagery is crucial for disaster response, demanding active, low-latency processing during image acquisition. We present Semantic-ATDOM, a novel framework that actively generates semantic 2D panoramic maps via integrating online SfM, incremental 3D Gaussian Splatting (3DGS) optimization, and 2D open-vocabulary segmentation. Specifically, we enhance incremental 3D Gaussian optimization with a hierarchical structure, propagating pixel-wise semantic labels from foundation models to 3D Gaussians via reliability-weighted mapping. To address inconsistent cross-view semantic labels, we introduce a multi-view fusion mechanism that incrementally updates semantic states of Gaussians using historical and incoming image contexts. For robust orthographic output, a heuristic strategy eliminates Gaussians with excessive scale and insufficient viewing-direction support. Experiments show that our framework achieves competitive performance compared to state-of-the-art methods on indoor scenes, and consistently outperforms existing approaches in semantic accuracy and per-image latency on large-scale UAV scenes. Project page: \url{https://semantic-atdom.pages.dev/}.
\end{abstract}

\section{Introduction}
\label{sec:introduction}
A true digital orthophoto map (TDOM) eliminates terrain relief displacement and building lean by orthorectifying imagery onto a common grid using a 3D surface model, making it widely applied in the field of digital city. Assigning land-cover classes (e.g., buildings, roads, vegetation) to TDOMs yields \textit{semantic TDOMs}, which provide direct, spatially accurate inputs for urban analysis. Ideally, progressively updated semantic TDOMs should reveal land-cover distributions \textit{while} UAV image acquisition continues, bringing real-time scene understanding into the mapping process that is vital for time-critical applications. However, generating semantic TDOMs on the fly remains an open challenge.
\begin{figure*}[t]
  \centering \includegraphics[width=\textwidth]{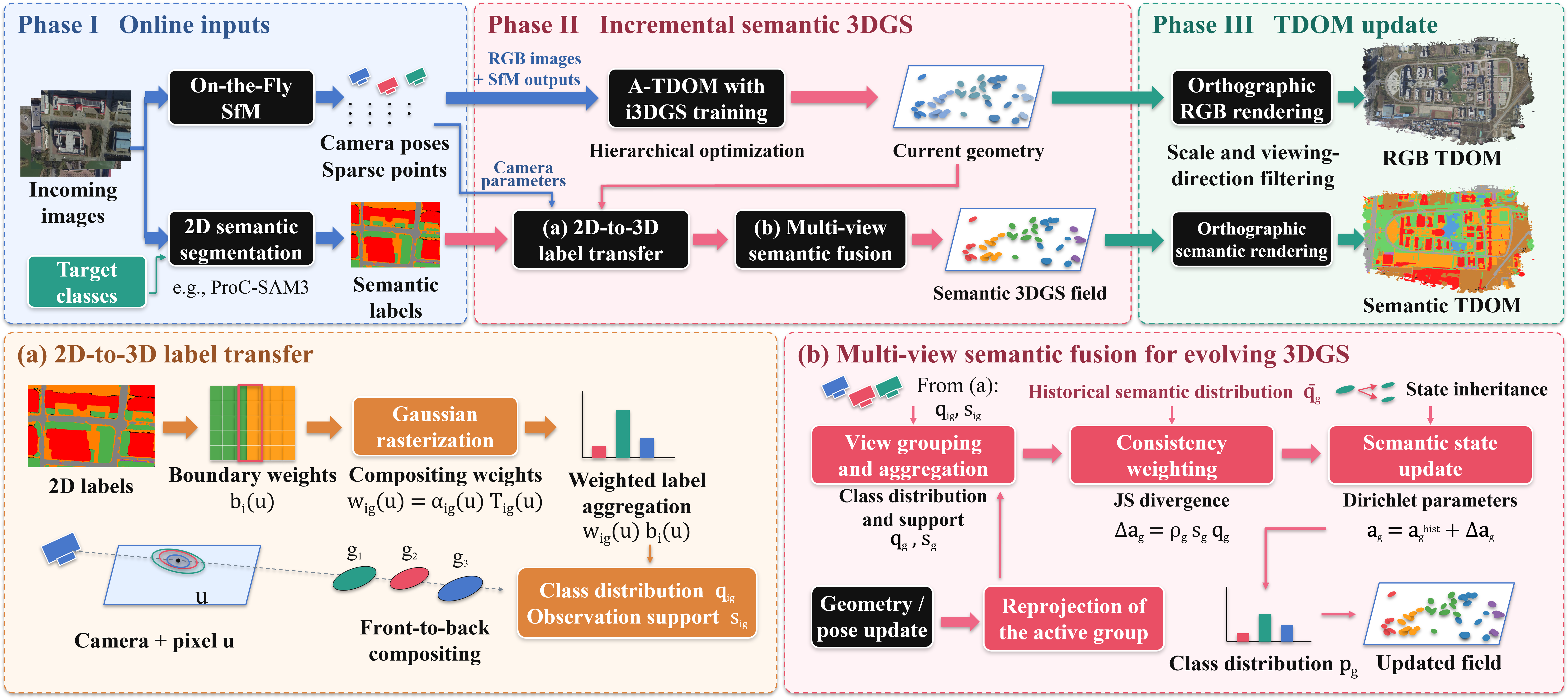} 
  \caption{Overview of Semantic-ATDOM. Images are processed in parallel by SfM and 2D segmentation. (a) Compositing and boundary weights transfer pixel labels to Gaussians, yielding per-view class distributions and observation support. (b) View grouping and consistency weighting update Gaussian semantic states. When geometry or camera poses change, we recompute and replace the semantic contribution of the latest group of overlapping views (the active group). RGB and semantic TDOMs share an orthographic grid.}
  \label{fig:framework}
\end{figure*}

Recent advances in 3D Gaussian Splatting (3DGS)~\cite{3dgs} have revolutionized scene reconstruction. Methods like On-the-Fly SfM~\cite{onthefly} enable online camera pose and sparse 3D structure estimation. A-TDOM~\cite{atdom} allows for progressive optimization of Gaussians and the rendering of high-quality RGB TDOMs as images arrive. i3DGS~\cite{i3dgs} uses a Gaussian hierarchy for incremental reconstruction. Concurrently, vision foundation models (e.g., SAM 3~\cite{sam3}, SegEarth-OV3~\cite{segearthov3}, and ProC-SAM3~\cite{procsam3}) provide powerful open-vocabulary 2D semantic parsing. While existing 3DGS-based semantic methods (e.g., Feature 3DGS~\cite{feature3dgs}, Gaussian Grouping~\cite{gaussiangrouping}, Continuous Semantic Splatting (CSS)~\cite{css}) successfully associate 2D semantics with 3D Gaussians, they are predominantly offline. Recent relevant online studies, such as SGS-SLAM~\cite{sgsslam}, Hier-SLAM~\cite{hierslam}, DNS-SLAM~\cite{dnsslam}, and OpenGS-SLAM~\cite{opengsslam}, embed semantic cues in RGB-D SLAM frameworks and are designed for dense, short-baseline indoor sequences. The closest online alternative, OpenMonoGS-SLAM~\cite{openmonogs}, can generate open-vocabulary semantics with only RGB frames but still focuses on indoor scenes. Online UAV mapping violates these assumptions: depth is not measured, inter-frame overlap can be limited and viewpoint changes can be large, and camera poses together with Gaussian topology keep evolving throughout the run. Fusing 2D labels into such an evolving representation, and rendering the result on the same orthographic grid as the RGB TDOM, is thus not addressed by existing designs.

Achieving this goal encounters three fundamental challenges distinct from offline or online perspective-view settings. \textbf{First, geometry-semantics synchronization.} Continuous pose refinement and Gaussian insertion, removal, and splitting alter 2D-to-3D projection correspondences, requiring the semantic states to be dynamically updated without accumulating historical errors. \textbf{Second, multi-view semantic conflict and noise.} In aerial imagery, a projected Gaussian footprint often crosses complex land-cover boundaries, and severe occlusions cause highly overlapping views to produce conflicting predictions. Naive accumulation leads to semantic bleeding and misclassification. \textbf{Third, orthographic rendering artifacts.} Unlike perspective rendering, orthographic projection for TDOM generation is highly sensitive to large, poorly constrained Gaussians in weakly observed regions, which can erroneously spread class labels far beyond their physical extents.


To address these challenges, we propose \textbf{Semantic-ATDOM}, a progressive framework for generating semantic TDOMs from successive UAV imagery. Built upon the A-TDOM geometric pipeline, our framework maintains and updates Gaussian semantic states in sync with incremental reconstruction. We introduce a geometry-aware multi-view semantic fusion mechanism that utilizes compositing and boundary weights for reliable 2D-to-3D label transfer, alongside view grouping and consistency weighting to resolve cross-view conflicts. Furthermore, we design a robust semantic orthographic rendering procedure that filters unreliable Gaussians and identifies unknown pixels based on geometric and semantic support, ensuring the semantic TDOM is strictly aligned with the RGB TDOM. The main contributions of this paper are threefold:
\begin{enumerate}
  \item We propose \textbf{Semantic-ATDOM}, the first progressive framework for generating semantic TDOMs from UAV imagery, seamlessly integrating online camera pose estimation, hierarchical Gaussian reconstruction, and open-vocabulary 2D segmentation in a continuous image-to-2D map pipeline.
  \item We introduce a geometry-aware multi-view semantic fusion mechanism tailored for evolving 3DGS. By leveraging compositing/boundary weights and consistency weighting with active-group updates, it effectively resolves cross-view semantic conflicts and maintains state consistency as camera poses and Gaussian topology change.
  \item We develop a robust semantic orthographic rendering strategy that mitigates label spreading via scale and viewing-direction filtering, and accurately identifies unknown regions, producing high-fidelity semantic TDOMs perfectly aligned with RGB TDOMs.
\end{enumerate}


\section{Method}
\label{sec:method}

\subsection{Framework Overview}
\label{sec:framework}

As shown in Fig.~\ref{fig:framework}, the proposed framework incrementally generates both RGB and semantic TDOMs in an online manner during UAV image acquisition. On-the-Fly SfM~\cite{onthefly} is employed for camera poses and sparse 3D structure, while an open-vocabulary segmentation model predicts pixel-wise semantic labels for a predefined set of $K$ classes specified by text prompts.

Based on the online framework of A-TDOM~\cite{atdom}, our online 3DGS is improved by hierarchical incremental optimization from i3DGS~\cite{i3dgs}. Gaussians are incrementally initialized from sparse SfM points, and their geometry and appearance are locally refined using each incoming image and its overlapping views~\cite{atdom}.

To mitigate the computational overhead of optimizing an evolving 3DGS field, we adapt the level of detail (LoD) to the projected scale of each Gaussian. For a Gaussian $g$ in view $i$, its projected scale in pixels is estimated as
\begin{equation}
  \ell_{ig} =
  \frac{f\,\sigma_{\max}(g)}
       {\|\bm{\mu}_g-\bm c_i\|_2},
  \label{eq:projectedscale}
\end{equation}
where $f$ is the focal length, $\sigma_{\max}(g)$ is the largest axis scale of $g$, and $\bm{\mu}_g$ and $\bm c_i$ are the Gaussian and camera centers. Neighboring Gaussians with subpixel projected scales are merged into coarser parent Gaussians for optimization. When a parent's projected scale reaches the refinement threshold in a subsequent training view, its stored children are restored.

To preserve fine-grained class information across LoD transitions, semantic states are maintained on the finest-level Gaussians. Based on the camera poses and Gaussian geometry, we can transfer 2D labels to the corresponding 3D Gaussians and incrementally fuse observations from multiple views.

\subsection{2D-to-3D Semantic Label Transfer}
\label{sec:transfer}

While directly reprojecting the finest-level Gaussians onto the image plane provides a baseline for 2D-to-3D label transfer, it is inherently flawed: a splatted 2D Gaussian often covers multiple pixels with different semantic labels, and conversely, multiple Gaussians may contribute to the same pixel.

Inspired by 3DGS~\cite{3dgs}, the standard compositing weight $w_{ig}(u)=\alpha_{ig}(u)T_{ig}(u)$ is applied to quantify the contribution of pixel $u$ in view $i$ to the semantic label of Gaussian $g$. Here, $\alpha_{ig}(u)$ is the effective opacity of $g$ at $u$, and $T_{ig}(u)$ is the transmittance via closer Gaussians along the viewing ray.

To mitigate semantic bleeding caused by projection errors near class boundaries, we introduce a boundary weight $b_i(u)=\beta+(1-\beta)\min(d_i(u),1)$, where $\beta$ is the minimum weight and $d_i(u)$ is the distance to the nearest label boundary, normalized by a predefined bandwidth. Unknown pixels are assigned zero weight ($b_i(u)$ = 0).

For each Gaussian, we aggregate the semantic labels of its splatted pixels using the combined weight $w_{ig}(u)b_i(u)$. Let $M_{ig}=\sum_u w_{ig}(u)$ denote its total compositing weight, and $V_{ig}=\sum_u w_{ig}(u)b_i(u)$ the total weight retained for semantic aggregation. For $V_{ig}>0$, the normalized weight of class $k$ is
\begin{equation}
  q_{igk} =
  \frac{\sum_{u:y_i(u)=k}w_{ig}(u)b_i(u)}
       {V_{ig}},
  \label{eq:distribution}
\end{equation}
where $y_i(u)$ denotes the semantic label of pixel $u$. This normalized weight forms the per-view semantic distribution $\bm q_{ig}$ for Gaussian $g$.

Notably, a similar semantic distribution could arise from either a few weakly weighted pixels or many reliable ones. To distinguish them, we further compute an observation support metric:
\begin{equation}
  s_{ig} =
  (1-e^{-M_{ig}})\frac{V_{ig}}{M_{ig}}.
  \label{eq:support}
\end{equation}
The first factor asymptotically approaches $1$ as the total compositing weight increases, while the second measures the fraction of weight retained after downweighting boundary pixels and excluding unknown pixels. Together, they govern multi-view  semantic fusion of $\bm q_{ig}$.

\subsection{Multi-view Semantic Fusion for Evolving 3DGS}
\label{sec:fusion}

After obtaining the initial 3DGS field~\cite{atdom}, the initial Gaussian semantic states $\bm a_g^{\mathrm{init}}$ are derived from multi-view fusion using observations from Eqs.~\eqref{eq:distribution} and~\eqref{eq:support}. In the evolving case, to fuse semantic cues from multiple views, we first group new incoming UAV images into an ``active group'' based on high spatial overlap (determined by the number of geometrically verified matches). More details of these two steps can be seen in Supp. Secs.~A and B.


Within the current active group $G$, we fuse semantic observations for each Gaussian $g$ using only views that provide valid labels. The resulting group semantic distribution $\bm q_g$ and group support $s_g$ are given by
\begin{equation}
  \bm q_g =
  \frac{\sum_{i\in G}s_{ig}\bm q_{ig}}
       {\sum_{i\in G}s_{ig}},
  \qquad
  s_g = 1-\prod_{i\in G}(1-s_{ig}).
  \label{eq:group}
\end{equation}
Views with higher observation support should make more contributions to the group semantic distribution. However, simply summing their support would disproportionately amplify the influence of highly overlapping views. Instead, the applied product formulation ensures that $s_g$ approaches $1$ with diminishing marginal increments as more observations are incorporated.

To prevent conflicting observations from destabilizing the semantic state, we use a consistency weight $\rho_g$ that penalizes deviations from historical consensus. Let $\bar{\bm q}_g$ be the support-weighted mean of semantic distributions from earlier historical groups. The weight $\rho_g$ decreases exponentially with the Jensen--Shannon divergence between $\bm q_g$ and $\bar{\bm q}_g$. A positive lower bound is maintained to allow new observations to correct earlier errors; if historical data is insufficient, we set $\rho_g=1$.

Similar to CSS~\cite{css}, we represent each Gaussian's semantic state by $K$ Dirichlet concentration parameters $\bm a_g$, initialized to $1/K$ per class. The current active group updates this state according to its support $s_g$ and consistency weight $\rho_g$:
\begin{equation}
  \Delta\bm a_g=\rho_g s_g\bm q_g,\qquad
  \bm a_g=\bm a_g^{\mathrm{hist}}+\Delta\bm a_g,
  \label{eq:state}
\end{equation}
where $\bm a_g^{\mathrm{hist}}$ contains the initial semantic information and the consistency-weighted updates accumulated from previous historical groups. Based on Eq.~\eqref{eq:state}, starting from $\bm a_g^{\mathrm{init}}$, the semantic cues of the evolving 3DGS are continuously fused and updated.

Since continuous updates to camera poses and Gaussian geometry alter the 2D-to-3D correspondences, the semantic states must be dynamically synchronized. When a new view enters the active group or existing 2D-3D correspondences change, we only need to recompute $\Delta\bm a_g$ for the affected Gaussians. Once the active group is done, its update is incorporated into the historical state. By only considering the active group, we avoid the heavy computation of all previously registered images. Furthermore, when an existing Gaussian is split to capture finer geometric details, its semantic parameters are inherited by the child Gaussians, ensuring semantic continuity across topological changes.


\subsection{Progressive Semantic Orthographic Mapping}
\label{sec:rendering}

To generate spatially aligned RGB and semantic TDOMs, we employ a robust orthographic projection strategy~\cite{atdom}. Semantically enriched 3D Gaussians are splatted along parallel orthographic rays onto a shared grid with a consistent Ground Sampling Distance (GSD), which incrementally expands as new images are acquired.

 Enormous Gaussians can cause semantic labels to bleed across object boundaries~\cite{opengsslam}, whereas simply removing them can yield visual holes in the TDOM. Therefore, Gaussian scale and viewing-direction support are investigated to select Gaussians for rendering. For scale filtering,  we define two thresholds ($\tau_1m_\sigma$, $\tau_2m_\sigma$), where $\tau_1<\tau_2$ and $m_\sigma$ is the median of the largest scales across all current Gaussians.  Gaussians with largest scale smaller than $\tau_1m_\sigma$ are retained, and those above $\tau_2m_\sigma$ are excluded. Intermediate-scale Gaussians are further assessed based on whether they are sufficiently constrained by multiple views.

Observations from similar or parallel viewing directions provide minimal depth constraints on a Gaussian, even if it appears in multiple images~\cite{torthopp}. Let $\mathcal C_g$ denote the set of registered views where Gaussian $g$ has a valid projection, and $\bm v_{ig}$ the unit vector from camera center $\bm c_i$ to Gaussian center $\bm{\mu}_g$. We measure the distribution of viewing directions by
\begin{equation}
  \bm H_g =
  \sum_{i\in\mathcal C_g}
  (\bm I-\bm v_{ig}\bm v_{ig}^{\mathsf T}),
  \qquad
  \eta_g =
  \frac{\lambda_{\min}(\bm H_g)}
       {\operatorname{tr}(\bm H_g)}.
  \label{eq:direction}
\end{equation}
Here, $\bm I$ is the identity matrix. Each view constrains the position of $g$ primarily in directions perpendicular to its viewing ray, represented by $\bm I-\bm v_{ig}\bm v_{ig}^{\mathsf T}$. When the viewing directions are nearly parallel, the position of $g$ remains weakly constrained along their common direction, resulting in a small minimum eigenvalue. Normalization by the trace makes $\eta_g$ comparable across different numbers of views. An intermediate-scale Gaussian is retained only when both the number of supporting views and $\eta_g$ meet their respective thresholds.

Let $\mathcal S$ denote the retained Gaussians. To extract the purely observation-driven semantic distribution, for Gaussians with semantic evidence, we subtract the initial uniform prior $1/K$ from each class parameter in $\bm a_g$ and normalize the remaining evidence to obtain the fused class distribution $\bm p_g$. The semantic rendering weight $r_g=1-1/\sum_k a_{gk}$ measures the fraction of total concentration derived from actual observations, yielding zero for unobserved Gaussians.

For a TDOM pixel $u$, the front-to-back alpha compositing under orthographic projection gives $w_g(u)$ as in Sec.~\ref{sec:transfer}. The probability of semantic label $k$ is computed as
\begin{equation}
  P(k\mid u)=
  \frac{\sum_{g\in\mathcal S}w_g(u)r_gp_{gk}}
       {\sum_{g\in\mathcal S}w_g(u)r_g}.
  \label{eq:pixelprob}
\end{equation}
The denominator measures pixel-level semantic support, while $\sum_{g\in\mathcal S}w_g(u)$ measures geometric coverage. The ratio of semantic support to geometric coverage represents the weighted average of $r_g$. If any of these three quantities falls below a preset threshold, the pixel is marked as unknown. Otherwise, it receives the most probable semantic label.

To enable efficient progressive rendering, we partition the orthographic grid into spatial tiles~\cite{atdom}. As new images arrive, we identify affected tiles by comparing the historical and current projected extents. Only newly covered and affected tiles are re-rendered for both RGB and semantic TDOMs, while unchanged tiles are reused (see Supp. Sec.~C for details).

\section{Experiments}

\subsection{Experimental Setup}

\textbf{Datasets, metrics, and hardware.}
We evaluate our framework on one indoor dataset of Replica~\cite{replica}, two UAV datasets equipped with GT 2D semantic labels (UDD M1~\cite{udd} and UAVScenes HKisland~\cite{uavscenes}), and two datasets for progressive 2D mapping evaluation (Phantom3~\cite{map2dfusion} and SHHY~\cite{bedoi}), for which we manually annotate semantic TDOMs as GT. We use mIoU and pixel accuracy (Acc.), counting unknown predictions as errors at valid GT pixels. The full pipeline runs on a workstation with two NVIDIA RTX 4090 GPUs.

\textbf{Reconstruction and fusion settings.}
For progressive UAV mapping, we initialize the Gaussian scene after 30 registered images and optimize it for 500 iterations, followed by 30 iterations per incoming image. The projected-scale thresholds for Gaussian merging and refinement are 0.5 and 1 pixel, respectively. The boundary band width is 2 pixels, with $\beta=0.25$. For view grouping, we use an overlap threshold of 0.4 and a maximum of four images per group. The lower bound on the consistency weight $\rho_g$ is 0.1.

\textbf{Orthographic rendering settings.}
We set $\tau_1=14$ and $\tau_2=50$. Intermediate-scale Gaussians require at least three supporting views and $\eta_g\geq0.10$. The thresholds for geometric coverage, pixel-level semantic support, and support-to-coverage ratio are 0.05, 0.01, and 0.05, respectively. 

\subsection{Indoor Semantic Reconstruction}
\label{sec:indoor}
To evaluate multi-view fusion mechanism independently of 2D segmentation noise, we use GT labels of eight Replica sequences~\cite{replica} as input. We sample every tenth frame, evaluate all registered views, and average results across all scenes. 

\begin{table}[!htbp]
\centering\footnotesize
\setlength{\tabcolsep}{1pt}
\caption{Semantic reconstruction on Replica using GT labels (mIoU, \%). R/O denote rooms/offices.}
\label{tab:indoor_gt}

\begin{tabular*}{\columnwidth}
{@{\extracolsep{\fill}}l*{5}{c}@{}}
\toprule
Scene
& \begin{tabular}{@{}c@{}}SNI-SLAM\\\cite{snislam}\end{tabular}
& \begin{tabular}{@{}c@{}}DNS-SLAM\\\cite{dnsslam}\end{tabular}
& \begin{tabular}{@{}c@{}}SGS-SLAM\\\cite{sgsslam}\end{tabular}
& \begin{tabular}{@{}c@{}}Hier-SLAM\\\cite{hierslam}\end{tabular}
& Ours \\
\midrule
R0 & 88.42 & 81.80 & 86.20 & 86.90 & 87.55 \\
R1 & 87.43 & 83.10 & 88.70 & 76.70 & 88.03 \\
R2 & 86.16 & 74.80 & 86.50 & 84.40 & 91.32 \\
O0 & 87.63 & 67.10 & 88.60 & 81.70 & 88.72 \\
O1 & 78.63 & 79.80 & 92.70 & 80.70 & 86.74 \\
O2 & 86.49 & 75.90 & 85.40 & 83.00 & 89.74 \\
O3 & 74.01 & 72.10 & 78.20 & 74.00 & 89.17 \\
O4 & 80.22 & 58.90 & 86.60 & 79.30 & 89.27 \\
\midrule
Mean
& 83.62
& 74.20 & 86.60 & 80.40 & \textbf{88.82} \\
\bottomrule
\end{tabular*}

\par\smallskip
\begin{minipage}{\columnwidth}
\footnotesize\raggedright
SNI-SLAM results are from OpenGS-SLAM~\cite{opengsslam}; other baselines are from OpenMonoGS-SLAM~\cite{openmonogs}.
\end{minipage}
\end{table}

As shown in Table~\ref{tab:indoor_gt}, by taking GT 2D image label as input, our method achieves the highest mean mIoU of 88.82\% across all indoor scenes, outperforming the second-best SGS-SLAM by 2.22\%. Notably, we yield the best mIoU in five out of eight indoor scenes. The advantage is particularly pronounced in complex environments like Office3 (O3), where our method yields 89.17\%, whereas all other baselines fall below 80\%. 

\begin{table}[!htbp]
\centering\footnotesize
\caption{Open-vocabulary semantic reconstruction on Replica (\%). Acc.: pixel accuracy. $^\ast$Class supervision.}
\label{tab:indoor_pred}
\setlength{\tabcolsep}{1pt}

\begin{tabular*}{\columnwidth}
{@{\extracolsep{\fill}}llrr@{}}
\toprule
Method & 2D model & mIoU & Acc. \\
\midrule
Feature 3DGS~\cite{feature3dgs} & LSeg & 29.77 & 75.49 \\
Semantic Gaussians~\cite{semanticgaussians} & LSeg & 27.11 & 71.20 \\
\midrule
\multirow{2}{*}{Gaussian Grouping$^\ast$~\cite{gaussiangrouping}} & SegEarth-OV3 & 65.42 & 89.94 \\
& SAM3 & 67.09 & 91.45 \\
\midrule
\multirow{2}{*}{Ours} & SegEarth-OV3 & \textbf{68.43} & 92.13 \\
& SAM3 & 67.45 & \textbf{92.79} \\
\bottomrule
\end{tabular*}
\par\smallskip
\begin{minipage}{\columnwidth}
\footnotesize\raggedright
More implementation details of compared methods are provided in Supp. Sec.~D.
\end{minipage}
\end{table}

To further evaluate open-vocabulary semantic reconstruction, three offline approaches are compared with ours using SegEarth-OV3 and SAM3. As reported in Table~\ref{tab:indoor_pred}, our method achieves the highest mIoU of 68.43\% with SegEarth-OV3 and the highest pixel accuracy of 92.79\% with SAM3. Given identical 2D semantic inputs, we consistently outperform Gaussian Grouping in both metrics, demonstrating that our progressive multi-view fusion can achieve highly competitive semantic reconstruction accuracy without relying on heavy offline semantic optimization.

\subsection{Aerial Novel-view Semantic Rendering}

To evaluate our framework's performance on outdoor UAV scenes, we investigate novel-view semantic rendering on UDD~\cite{udd} and UAVScenes HKisland~\cite{uavscenes} using four open-vocabulary segmentation models. We reserve five images per scene exclusively for evaluation; these images are used only for SfM and excluded from Gaussian reconstruction and semantic fusion. The rendered semantic maps are then evaluated against the GT 2D semantic annotations.

\begin{table}[!htbp]
\centering
\footnotesize
\caption{Novel-view semantic rendering results (\%).}
\label{tab:heldout}

\begin{tabular*}{\columnwidth}{@{\extracolsep{\fill}}lrrrr@{}}
\toprule
\multirow[c]{2}{*}[-0.5ex]{2D frontend}
    & \multicolumn{2}{c}{UDD}
    & \multicolumn{2}{c}{HKisland} \\
\cmidrule(lr){2-3}\cmidrule(l){4-5}
    & mIoU & Acc & mIoU & Acc \\
\midrule
ProC-SAM3    & \textbf{80.56} & \textbf{93.71}
             & \textbf{84.82} & \textbf{96.12} \\
SegEarth-OV3 & 78.43 & 93.17 & 77.21 & 95.84 \\
SAM3         & 77.30 & 92.02 & 65.28 & 95.01 \\
SAM3.1       & 75.54 & 89.81 & 65.50 & 94.86 \\
\bottomrule
\end{tabular*}
\end{table}
\begin{figure}[!htbp]
\centering
\includegraphics[width=.89\columnwidth]{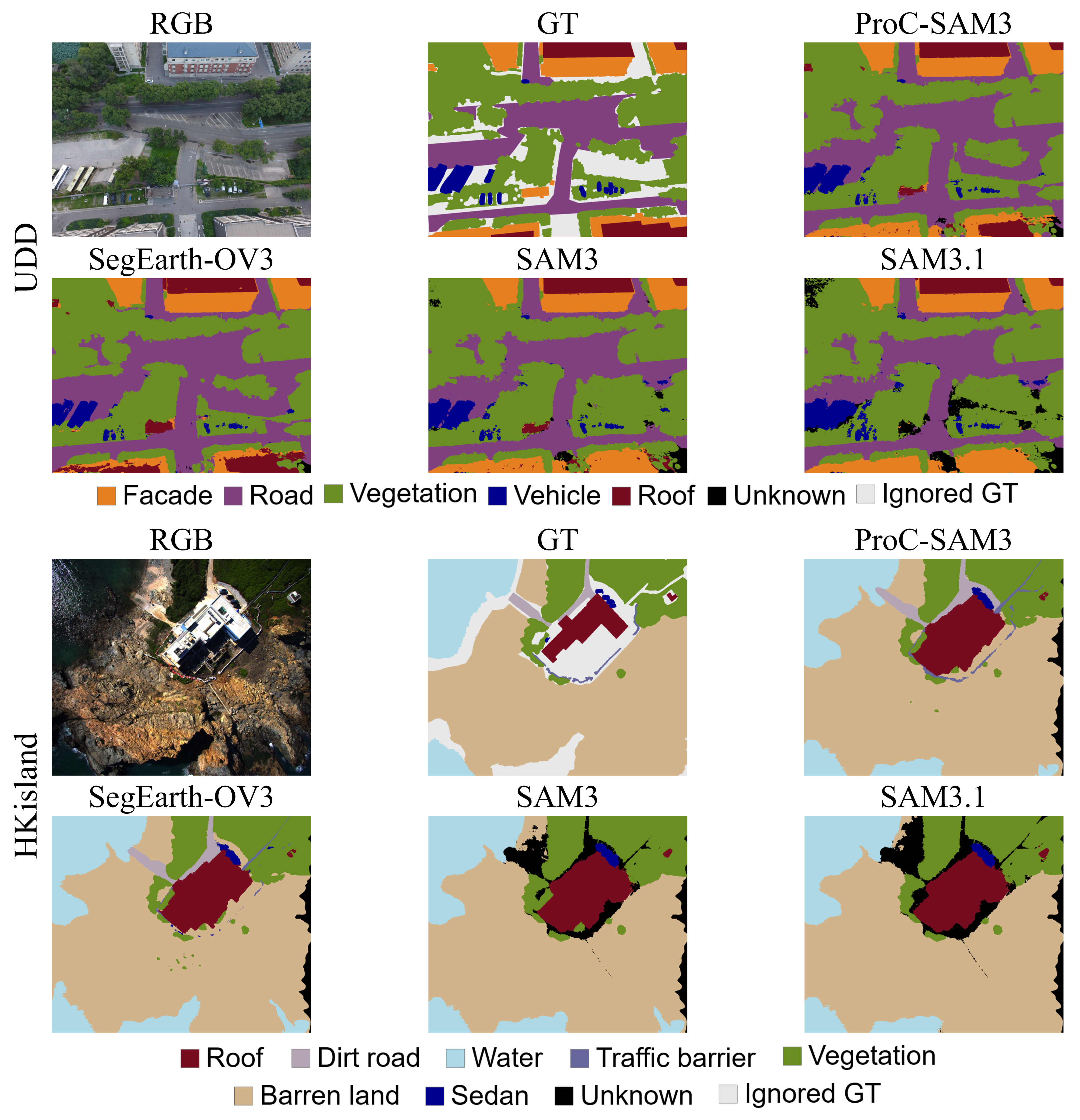}
\caption{Novel-view semantic rendering on UDD and HKisland.}
\label{fig:heldout}
\end{figure}

As visualized in Fig.~\ref{fig:heldout} and quantified in Table~\ref{tab:heldout}, our framework demonstrates excellent plug-and-play compatibility with various open-vocabulary foundation models to accurately render semantic images in both UAV scenes. With ProC-SAM3 specifically tailored for remote sensing, it achieves the highest mIoU of 80.56\% on UDD and 84.82\% on HKisland, proving the robustness of our semantic rendering pipeline across diverse aerial scenarios. Additional visual results are provided in Supp. Sec.~E.

\subsection{Incremental Online 3DGS Reconstruction}

To assess incremental 3DGS reconstruction, we compare our method with three online 3DGS methods on UDD and HKisland. The PSNR, SSIM  and reconstruction time efficiency in FPS are compared.

\begin{table}[!htbp]
\centering\footnotesize
\caption{Comparison of incremental online 3DGS reconstruction. $N$ denotes the number of Gaussians in millions.}
\label{tab:geometry}

\begin{tabular*}{\columnwidth}{@{\extracolsep{\fill}}lrrrr@{}}\toprule
Method & PSNR$\uparrow$ & SSIM$\uparrow$ & FPS$\uparrow$ & $N$ \\ \midrule
\multicolumn{5}{c}{UDD} \\
On-the-Fly GS~\cite{ontheflygs} & 24.35 & 0.6399 & 0.164 & 2.242 \\
A-TDOM~\cite{atdom} & 23.91 & 0.6400 & 0.367 & 0.451 \\
On-the-fly NVS~\cite{ontheflynvs} & 22.34 & 0.6002 & 0.567 & 15.530 \\
Ours & \textbf{25.66} & \textbf{0.7173} & \textbf{0.721} & 6.717 \\
\midrule
\multicolumn{5}{c}{HKisland} \\
On-the-Fly GS~\cite{ontheflygs} & 22.66 & 0.7195 & 0.394 & 1.012 \\
A-TDOM~\cite{atdom} & 22.65 & 0.7917 & 0.464 & 1.002 \\
On-the-fly NVS~\cite{ontheflynvs} & 23.19 & 0.7686 & 1.147 & 1.617 \\
Ours & \textbf{24.71} & \textbf{0.8227} & \textbf{1.258} & 3.010 \\
\bottomrule\end{tabular*}\end{table}

From Table~\ref{tab:geometry}, the proposed Semantic-ATDOM achieves the highest PSNR, SSIM, and FPS on both datasets, demonstrating its superiority in accelerating incremental 3DGS reconstruction while also improving rendering quality. Qualitative comparisons are provided in Supp. Sec.~F.

\subsection{Progressive Online Semantic TDOM Generation}

To the best of our knowledge, there is no existing study on progressive semantic TDOM generation. We compare three solutions: (1) \textbf{Direct 2D}, a straightforward approach that progressively segments the intermediate rendered RGB TDOM using open-vocabulary segmentation models;(2) \textbf{Semantic Gaussians}~\cite{semanticgaussians} and (3) \textbf{Feature 3DGS}~\cite{feature3dgs}, two offline solutions using the same training settings as Sec.~\ref{sec:indoor}, which can only produce final semantic TDOMs after convergence.


Semantic TDOMs are evaluated against manual semantic annotations of seven land-cover classes at four mapping stages (25\%, 50\%, 75\%, and 100\% of registered images) to demonstrate progressive capabilities.

\begin{table}[!htbp]
\centering
\footnotesize
\caption{Semantic TDOM results (mIoU, \%) at four mapping stages.}
\label{tab:tdom}
\setlength{\tabcolsep}{1pt}

\begin{tabular*}{\columnwidth}{@{\extracolsep{\fill}}llrrrr@{}}
\toprule
2D model & Method & 25\% & 50\% & 75\% & 100\% \\
\midrule
\multicolumn{6}{c}{\textbf{Phantom3}} \\
\multirow{2}{*}{ProC-SAM3} & Ours
& \textbf{71.43} & \textbf{76.29} & \textbf{76.22} & \textbf{78.15} \\
& Direct 2D & 53.05 & 60.92 & 63.41 & 67.56 \\
\multirow{2}{*}{SegEarth-OV3} & Ours & 65.95 & 67.41 & 68.58 & 69.53 \\
& Direct 2D & 39.63 & 46.59 & 53.61 & 58.12 \\
\midrule
\multicolumn{2}{l}{Semantic Gaussians~\cite{semanticgaussians}}
& --- & --- & --- & 23.25 \\
\multicolumn{2}{l}{Feature 3DGS~\cite{feature3dgs}}
& --- & --- & --- & 21.39 \\
\midrule
\multicolumn{6}{c}{\textbf{SHHY}} \\
\multirow{2}{*}{ProC-SAM3} & Ours
& \textbf{68.91} & \textbf{72.65} & \textbf{70.49} & \textbf{71.71} \\
& Direct 2D & 52.84 & 57.75 & 56.89 & 57.99 \\
\multirow{2}{*}{SegEarth-OV3} & Ours & 63.73 & 67.12 & 66.94 & 67.74 \\
& Direct 2D & 46.17 & 51.19 & 51.82 & 54.29 \\
\midrule
\multicolumn{2}{l}{Semantic Gaussians~\cite{semanticgaussians}}
& --- & --- & --- & 36.05 \\
\multicolumn{2}{l}{Feature 3DGS~\cite{feature3dgs}}
& --- & --- & --- & 36.08 \\
\bottomrule
\end{tabular*}
\end{table}

\begin{figure}[!htbp]
\centering
\includegraphics[width=\columnwidth]{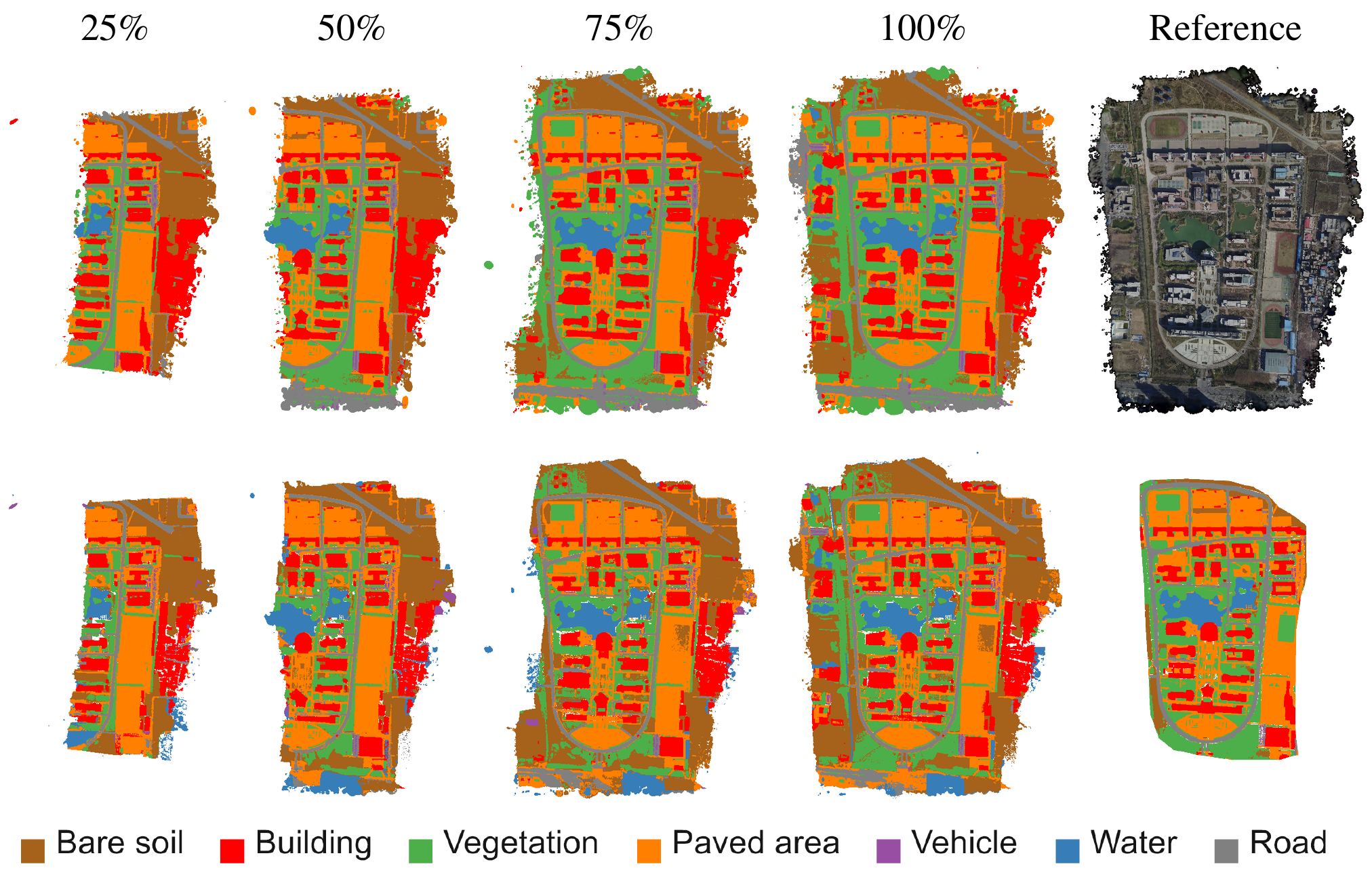}
\caption{Progressive semantic TDOM generation on Phantom3 using ProC-SAM3. Top: Ours. Bottom: Direct 2D. Right: final RGB TDOM and GT.}
\label{fig:progressive}
\end{figure}

As shown in Table~\ref{tab:tdom}, our Semantic-ATDOM consistently and significantly outperforms Direct 2D across all four progressive stages on both datasets. By integrating semantic observations from multiple viewpoints, our method produces highly accurate semantic TDOMs even at early mapping stages and progressively extends their coverage as new images arrive (as illustrated in Fig.~\ref{fig:progressive}). The final generated semantic TDOMs also achieve higher mIoU than both offline methods.

\begin{figure}[!htbp]
\centerline{\includegraphics[width=.95\columnwidth]{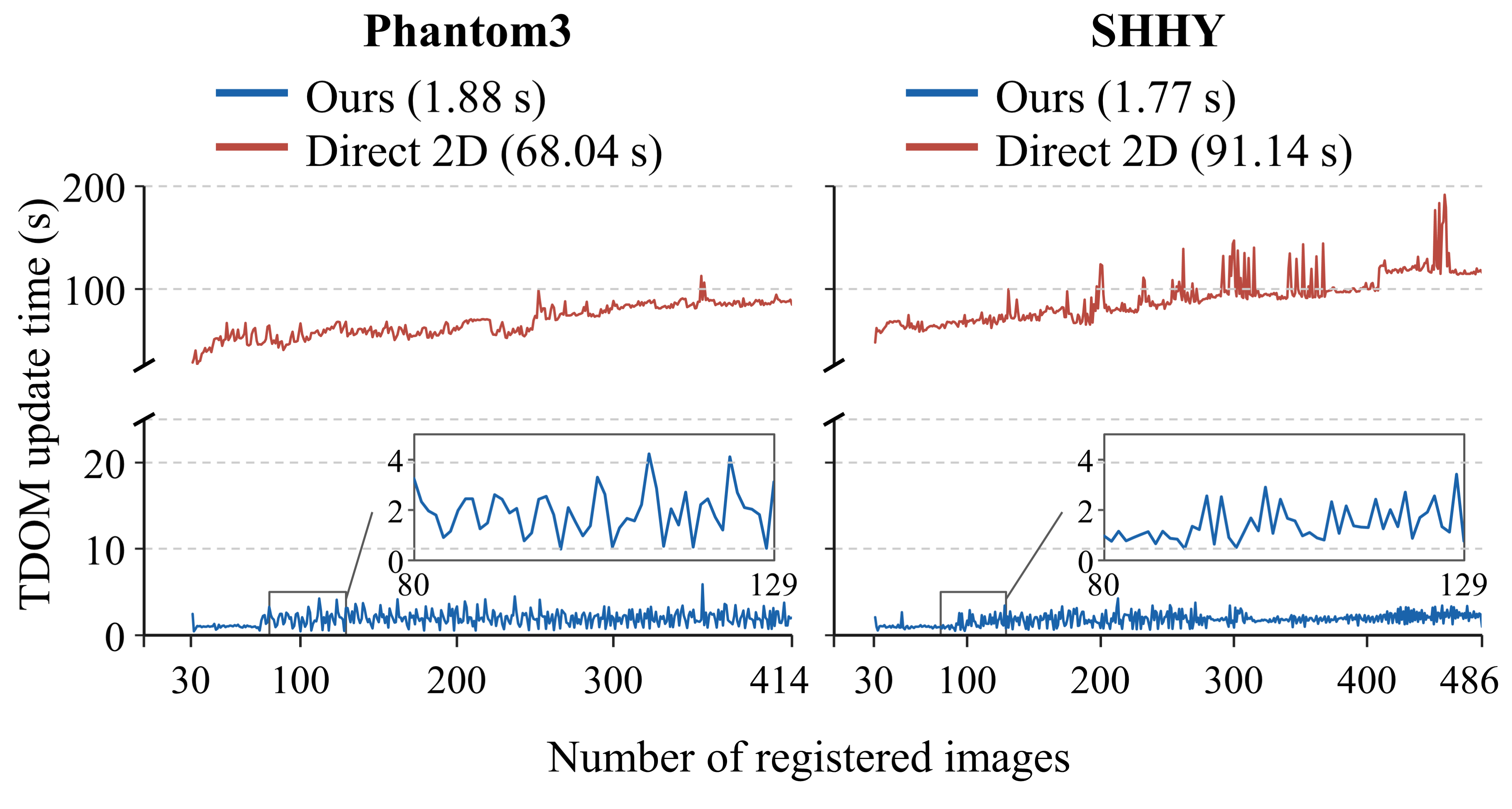}}
\caption{Comparison of TDOM update times with ProC-SAM3.}
\label{fig:efficiency}
\end{figure}

Beyond semantic accuracy, our framework drastically reduces computational overhead. While Direct 2D iteratively re-segments the entire expanding RGB TDOM, our method updates Gaussian semantic states and renders only the affected tiles. With ProC-SAM3, the mean TDOM update times on Phantom3 and SHHY are merely 1.88 and 1.77~s for our method compared to 68.04 and 91.14~s for Direct 2D. The progressive processing time curves are shown in Fig.~\ref{fig:efficiency}. For reference, offline processing averages 12.17 and 10.16~s per image for Semantic Gaussians and 52.53 and approximately 43.83~s for Feature 3DGS.  More visual results can be found in Supp. Sec.~G.

\section{Conclusion}

We presented Semantic-ATDOM, an incremental framework for near real-time semantic TDOM generation from UAV imagery. By integrating hierarchical 3D Gaussian optimization with open-vocabulary segmentation and multi-view fusion, it progressively reconstructs geometry and updates semantic states. Scale- and viewing-direction-aware filtering ensures high-fidelity orthographic rendering. Extensive experiments demonstrate that our method achieves superior reconstruction quality and efficiency, consistently outperforming direct TDOM segmentation. With an average update time of under two seconds, Semantic-ATDOM provides a highly practical solution for time-critical disaster response.


\raggedbottom
\appendix
\setcounter{figure}{0}
\setcounter{table}{0}
\setcounter{equation}{0}

\renewcommand{\thefigure}{S\arabic{figure}}
\renewcommand{\thetable}{S\arabic{table}}
\renewcommand{\theequation}{S\arabic{equation}}

\renewcommand{\theHfigure}{S\arabic{figure}}
\renewcommand{\theHtable}{S\arabic{table}}
\renewcommand{\theHequation}{S\arabic{equation}}

\renewcommand{\thesection}{\Alph{section}}
\renewcommand{\thesectiondis}{\Alph{section}.}
\renewcommand{\thesubsection}{\thesection.\arabic{subsection}}
\renewcommand{\thesubsectiondis}{\thesection.\arabic{subsection}.}


\section{Initialization}
\label{sup:init}
\subsection{Initialize 3DGS Field}
To initialize the 3DGS field, this paper employs the strategy of A-TDOM~\cite{atdom}, starting initial 3DGS field training after 30 images are successfully registered. In general, sparse SfM points from initial images cover only part of the visible surfaces. Based on i3DGS~\cite{i3dgs}, we align monocular depth estimates from the initial RGB images with sparse SfM depths. These estimates guide stereo matching across neighboring views. We back-project the resulting depths to initialize additional dense Gaussians for an improved initialization.

\subsection{Initialize Gaussian Semantic States}
\label{sup:semanticinit}
We initialize the semantic states of the finest-level Gaussians from the same initial images as above, whose semantic labels are transferred from 2D-3D as described in Sec.~2.2 of the main paper and group the images by spatial overlap (Sec.~\ref{sup:grouping}). Given the resulting groups $\mathcal G_0$ and the symmetric prior $\bm a_0=(1/K,\ldots,1/K)$, the initial semantic state of Gaussian $g$ is
\begin{equation}
 \bm a_g^{\mathrm{init}}=\bm a_0+
 \sum_{G\in\mathcal G_0}\Delta\bm a_{Gg},
 \label{sup:eq:init}
\end{equation}
where $\Delta\bm a_{Gg}=\rho_{Gg}s_{Gg}\bm q_{Gg}$ is the contribution of group $G$ to Gaussian $g$. Here, $\rho_{Gg}$, $s_{Gg}$, and $\bm q_{Gg}$ denote the consistency weight, group support, and group semantic distribution, respectively. Only groups with valid observations of $g$ contribute to the sum.

\section{Multi-view Semantic Fusion for Evolving 3DGS}
\label{sup:formulation}

\subsection{View Grouping}
\label{sup:grouping}
Typically, a 3D Gaussian can be observed in multiple UAV images. Since highly overlapping images often capture the same 3D surfaces from different viewpoints, their segmentation errors might be correlated~\cite{marques2024overconfidence}. Directly accumulating these observations may repeatedly reinforce the same errors.

We therefore group highly overlapping images and fuse their semantic observations for each Gaussian. This allows multiple views to jointly determine the same corresponding 3D Gaussian's semantic distribution while limiting the cumulative influence of correlated observations.

The group currently receiving images is the active group. To decide whether an incoming image $i$ expands this group, we measure its overlap with the first image $j$ of the group as
\begin{equation}
 o_{ij}=\frac{N_{ij}}{\min(N_i,N_j)},
 \label{sup:eq:overlap}
\end{equation}
where $N_{ij}$ is the number of geometrically verified matches and $N_i,N_j$ are the keypoint counts. Image $i$ starts a new group if $o_{ij}$ falls below the overlap threshold or the group is full.

For Gaussian $g$ sharing the same image groups, only views providing valid labels contribute to the group semantic distribution $\bm q_g$, with weights proportional to their observation supports. The group support $s_g$ is bounded by $1$. For a single valid view $i$, $\bm q_g=\bm q_{ig}$ and $s_g=s_{ig}$.

\subsection{Progressive Semantic State Updates}
As images are being captured, the reconstruction progresses and 3DGS evolves. New observations can revise the semantic state of a Gaussian. For example, a conflicting label can shift the fused distribution away from a class consistently supported by earlier views. To mitigate this effect, we weight the active group update by its agreement with earlier observations of the same Gaussian.

Let $\mathcal H_g$ denote the completed groups with valid observations of $g$. If too few groups contribute or their total support is too low for a reliable comparison, we set $\rho_g=1$. Otherwise, we compute the historical distribution as
\begin{equation}
 \bar{\bm q}_g =
 \frac{\sum_{G\in\mathcal H_g}s_{Gg}\bm q_{Gg}}
      {\sum_{G\in\mathcal H_g}s_{Gg}}.
 \label{sup:eq:reference}
\end{equation}

The Jensen--Shannon divergence between $\bm q_g$ and $\bar{\bm q}_g$ is used to compute the consistency weight
\begin{equation}
 \rho_g=\rho_{\min}+(1-\rho_{\min})
 \exp[-\operatorname{JS}(\bm q_g,\bar{\bm q}_g)/T],
 \label{sup:eq:consistency}
\end{equation}
where $T$ controls how rapidly the weight decreases with increasing divergence. The positive lower bound $\rho_{\min}$ allows new observations to correct earlier errors.

As new views join the active group, both $\bm q_g$ and $s_g$ may change. Refining camera poses and Gaussian geometry can also change which pixels contribute to $g$ in earlier views of the group. We repeat label transfer within the active group to account for the revised 2D-to-3D correspondences.

To avoid counting the same observations repeatedly, we recompute the active group contribution $\Delta\bm a_g$ for each affected Gaussian and replace its previous value. The historical state $\bm a_g^{\mathrm{hist}}$ contains the symmetric prior $\bm a_0$ and the consistency-weighted updates from completed groups. Only the final contribution of the active group enters $\bm a_g^{\mathrm{hist}}$ when the group closes.

If the last group is still active when initialization ends, $\bm a_g^{\mathrm{init}}$ in Eq.~\eqref{sup:eq:init} includes its contribution from the initial views. Subsequent views can revise this contribution before it enters $\bm a_g^{\mathrm{hist}}$.
\begingroup

Incremental reconstruction can also split a Gaussian to represent finer geometric details. Each child inherits the Dirichlet concentration parameters of its parent, preserving the fused class distribution. Subsequent observations update each child according to its own projection and visibility.

\section{Progressive Semantic Orthographic Mapping}
\label{sup:map}

\subsection{Orthographic Projection}
Maintaining a consistent orthographic projection in an incremental evolving manner is necessary. The projection direction is determined during the initial stage, which uses the normal of the plane fitted to the initial camera centers. A nearly linear flight path can leave the plane normal poorly constrained. If the fit is unstable or the normal disagrees with the camera viewing directions, we instead estimate the plane from sparse SfM points. Candidate planes are compared by the number of supporting points, agreement with the viewing directions, and consistency of camera-to-plane distances. If neither estimate is reliable, we simply use the viewing direction of the first image by assuming it is a nadir image.

A 3D point $\bm x$ is projected onto the shared TDOM grid at
\begin{equation}
 \bm u(\bm x)=\frac{1}{\delta}
 \begin{bmatrix}\bm e_x^{\mathsf T}\\ \bm e_y^{\mathsf T}\end{bmatrix}
 (\bm x-\bm o),
 \label{sup:eq:grid}
\end{equation}
where $\bm e_x,\bm e_y$ are orthogonal unit vectors in the map plane, $\bm o$ is the grid origin in 3D, and $\delta$ is the ground sampling distance (GSD). Fixing the axes, origin, and resolution preserves the grid coordinates of each 3D location as the maps expand.

\subsection{Progressive Tile Updates}
As new images arrive, the TDOM progressively expands, and previously reconstructed regions may undergo geometric or semantic refinements. To avoid the prohibitive cost of full-map re-rendering, we partition the shared orthographic grid into spatial tiles, enabling efficient localized updates.

Optimizing the position, scale, or rotation of a Gaussian alters its projected footprint on the TDOM. A tile is marked as affected if a Gaussian projects onto it either before or after the optimization step. Re-rendering these specific tiles effectively removes outdated contributions from regions the Gaussian no longer covers, while accurately integrating its updated geometric and appearance properties.

Furthermore, even with fixed geometry, incoming semantic observations continuously refine the semantic TDOM. For each Gaussian $g$, the fused class distribution $\bm p_g$ dictates how its contribution is allocated across semantic categories, while the semantic rendering weight $r_g$ modulates its overall visibility at each pixel. Any update to $\bm p_g$ or $r_g$ necessitates re-rendering the tiles covered by $g$. Similarly, updates to the RGB appearance or the insertion and deletion of Gaussians alter the composited contributions within the affected tiles.

During the update phase, we identify all affected or newly covered tiles and re-render both the RGB and semantic TDOMs for these specific regions using the complete set of contributing Gaussians. Unaffected tiles retain their previously rendered results, ensuring that the computational cost scales with the area of change rather than the total map size.

\section{Indoor Semantic Reconstruction}
\label{sup:experiments}
\begin{table*}[!t]
\centering\footnotesize
\setlength{\tabcolsep}{2pt}
\renewcommand{\arraystretch}{0.91}
\caption{Complete Replica mIoU (\%). R0--R2 denote rooms and O0--O4 offices. $^\ast$Class supervision in Tables~S1 and~S2.}
\label{sup:replica_miou}
\begin{tabular*}{\textwidth}{@{\extracolsep{\fill}}llccccccccc@{}}\toprule
Method & 2D model & R0 & R1 & R2 & O0 & O1 & O2 & O3 & O4 & Mean\\\midrule
Feature 3DGS~\cite{feature3dgs} & LSeg & 24.38 & 24.85 & 31.31 & 26.49 & 24.86 & 34.71 & 27.72 & 43.85 & 29.77\\
Semantic Gaussians~\cite{semanticgaussians} & LSeg & 22.12 & 20.01 & 25.54 & 22.95 & 23.38 & 35.67 & 26.91 & 40.30 & 27.11\\
\midrule
\multirow{4}{*}{Gaussian Grouping$^\ast$~\cite{gaussiangrouping}} & ProC-SAM3 & 71.37 & 71.21 & 71.07 & 59.34 & 52.53 & 71.48 & 66.81 & 66.06 & 66.23\\
 & SegEarth-OV3 & 68.51 & 71.70 & 75.50 & 54.75 & 45.88 & 69.28 & 70.39 & 67.39 & 65.42\\
 & SAM3 & 68.21 & 73.29 & 72.26 & 58.40 & 55.26 & 72.82 & 67.41 & 69.06 & 67.09\\
 & SAM3.1 & 65.59 & 71.05 & 73.74 & 57.18 & 51.84 & 72.55 & 69.65 & 69.45 & 66.38\\
\midrule
\multirow{4}{*}{Ours} & ProC-SAM3 & 70.51 & 71.14 & 71.93 & 62.51 & 59.13 & 71.47 & 68.11 & 64.31 & 67.39\\
 & SegEarth-OV3 & 69.39 & 73.22 & 77.07 & 62.07 & 55.11 & 73.17 & 69.88 & 67.55 & 68.43\\
 & SAM3 & 68.00 & 74.37 & 72.19 & 59.69 & 56.71 & 71.12 & 67.02 & 70.53 & 67.45\\
 & SAM3.1 & 65.16 & 73.73 & 71.81 & 58.54 & 51.51 & 70.93 & 67.62 & 70.19 & 66.19\\
\bottomrule\end{tabular*}\par\medskip
\setlength{\tabcolsep}{2pt}
\caption{Complete Replica pixel accuracy (\%).}
\label{sup:replica_acc}
\begin{tabular*}{\textwidth}{@{\extracolsep{\fill}}llccccccccc@{}}\toprule
Method & 2D model & R0 & R1 & R2 & O0 & O1 & O2 & O3 & O4 & Mean\\\midrule
Feature 3DGS~\cite{feature3dgs} & LSeg & 45.99 & 75.90 & 85.74 & 73.84 & 58.50 & 94.49 & 90.00 & 79.45 & 75.49\\
Semantic Gaussians~\cite{semanticgaussians} & LSeg & 45.04 & 70.80 & 73.03 & 65.13 & 53.56 & 93.91 & 89.46 & 78.64 & 71.20\\
\midrule
\multirow{4}{*}{Gaussian Grouping$^\ast$~\cite{gaussiangrouping}} & ProC-SAM3 & 95.80 & 94.05 & 96.14 & 91.69 & 72.45 & 97.24 & 96.20 & 90.22 & 91.72\\
 & SegEarth-OV3 & 95.47 & 92.49 & 96.37 & 89.40 & 65.19 & 94.83 & 96.44 & 89.32 & 89.94\\
 & SAM3 & 95.10 & 94.66 & 94.44 & 91.64 & 71.86 & 97.99 & 96.34 & 89.53 & 91.45\\
 & SAM3.1 & 95.43 & 95.26 & 94.75 & 91.90 & 72.90 & 97.97 & 96.41 & 89.38 & 91.75\\
\midrule
\multirow{4}{*}{Ours} & ProC-SAM3 & 95.70 & 93.38 & 96.55 & 92.36 & 75.42 & 97.71 & 96.88 & 91.38 & 92.42\\
 & SegEarth-OV3 & 95.91 & 93.22 & 96.67 & 92.50 & 68.35 & 98.09 & 96.97 & 95.34 & 92.13\\
 & SAM3 & 95.43 & 95.72 & 96.06 & 92.11 & 73.00 & 97.65 & 96.77 & 95.58 & 92.79\\
 & SAM3.1 & 95.21 & 96.56 & 95.97 & 92.07 & 74.20 & 97.57 & 96.74 & 95.50 & 92.98\\
\bottomrule\end{tabular*}
\par
\smallskip
\end{table*}
\begin{figure*}[!t]\centering
\includegraphics[width=\textwidth,trim=0 0.5bp 0 5.5bp,clip]{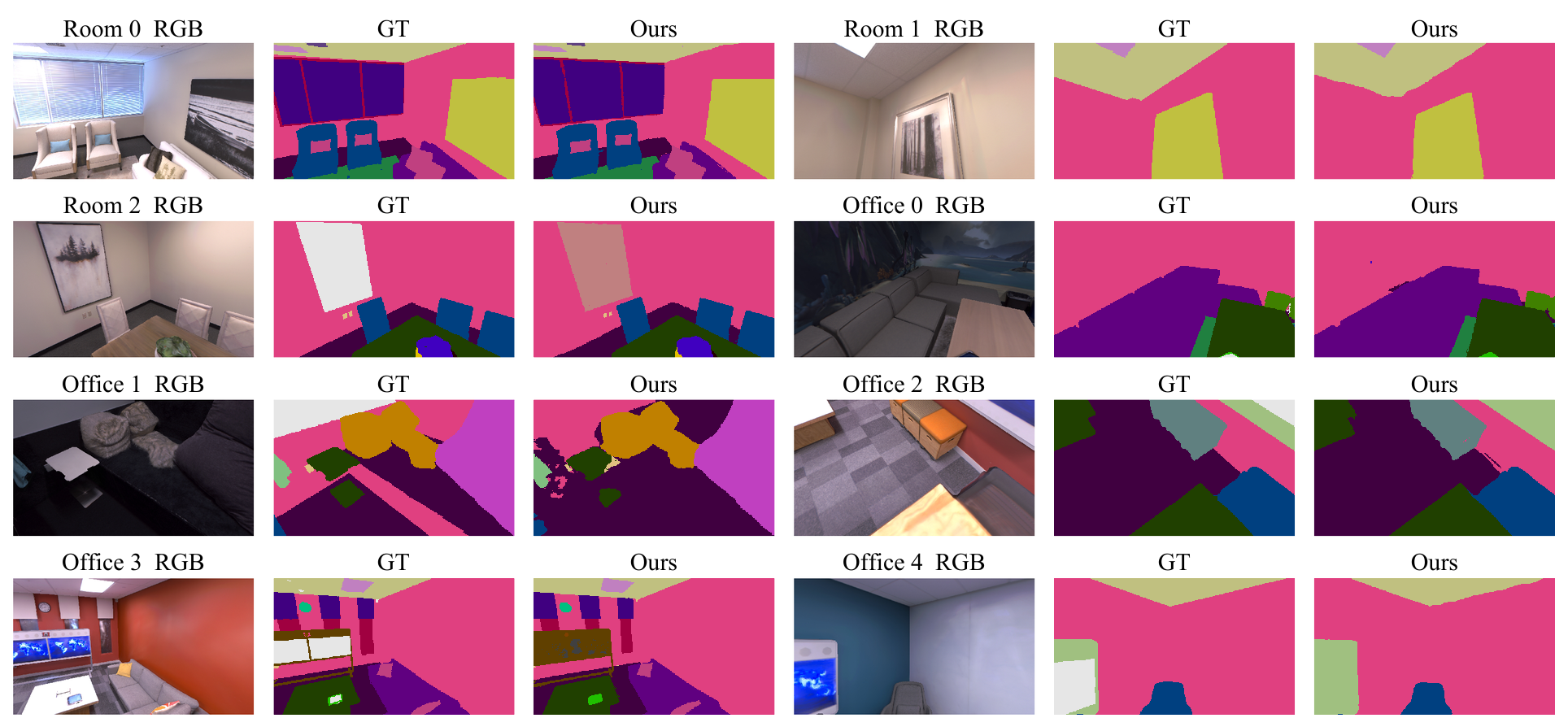}
\caption{Selected Replica reconstructions using SegEarth-OV3. Each scene shows RGB, GT, and Ours.}
\label{sup:replica_visual}
\end{figure*}
\begin{figure*}[!t]
\centering
\includegraphics[width=.97\textwidth]{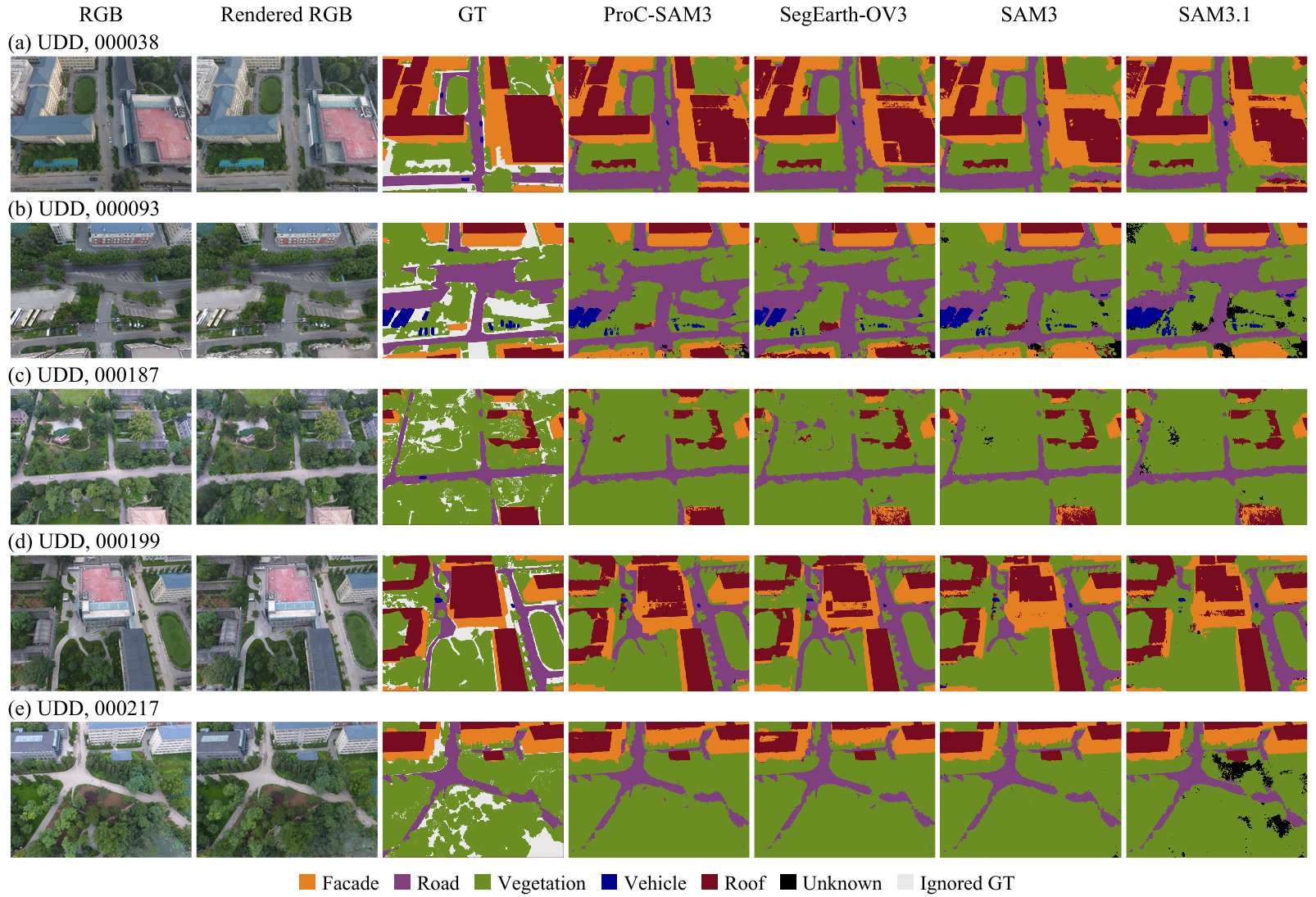}
\caption{UDD novel-view semantic rendering.}
\label{sup:novel_udd}
\end{figure*}

\subsection{Evaluation Protocol}
\label{sup:settings}
\textbf{Fusion settings across experiments.} For Gaussian $g$, we apply Eq.~\eqref{sup:eq:consistency} with $T=0.1$ once at least two completed groups provide valid observations and their combined support reaches $1$.

\textbf{Replica evaluation.}
The Replica sequences follow the data preparation of SGS-SLAM~\cite{sgsslam}. The complete text prompts are given in Sec.~\ref{sup:prompts}.

Classes absent from both the prediction and GT are excluded from mIoU. Replica results are averaged equally across scenes.

\endgroup

\subsection{Complete Indoor Results}
Without specified claims, the offline methods use training settings based on their original papers. Feature 3DGS~\cite{feature3dgs} jointly optimizes appearance and semantic features for 5,000 iterations. Semantic Gaussians~\cite{semanticgaussians} uses its 2D projection branch after 10,000 RGB training iterations. Gaussian Grouping~\cite{gaussiangrouping} is trained for 30,000 iterations with class labels from the same segmentation model used by Ours. Feature 3DGS and Semantic Gaussians use the same settings in Sec.~\ref{sup:tdom}.

Tables~\ref{sup:replica_miou} and~\ref{sup:replica_acc} extend the per-scene comparison to ProC-SAM3 and SAM3.1. First, compared with Feature 3DGS and Semantic Gaussians, methods that employed pre-trained open-vocabulary semantic segmentation foundation models are much better. Furthermore, by incorporating our online frameworks, both the average mIOU and pixel accuracy are improved, noting that we do online training rather than offline training. Figure~\ref{sup:replica_visual} shows all eight scenes with SegEarth-OV3.

\section{Novel-view Semantic Rendering on UAV Images}
\label{sup:heldout}
Figures~\ref{sup:novel_udd} and~\ref{sup:novel_hkisland} compare the rendered labels with the GT annotations provided by UDD and HKisland for five novel views per scene. We use these images only in online SfM. Black area denotes unknown predictions. We exclude the \textit{Other} class from the UDD evaluation. It can be found that, overall, the employed open-vocabulary segmentation model is capable of generating semantics that are basically consistent with GT on UAV images, in which ProC-SAM3 is slightly better than the other three.  

\makeatletter
\newcommand{\suppHKTop}{%
\noindent\begin{minipage}{\textwidth}
\centering
\includegraphics[width=.97\textwidth]{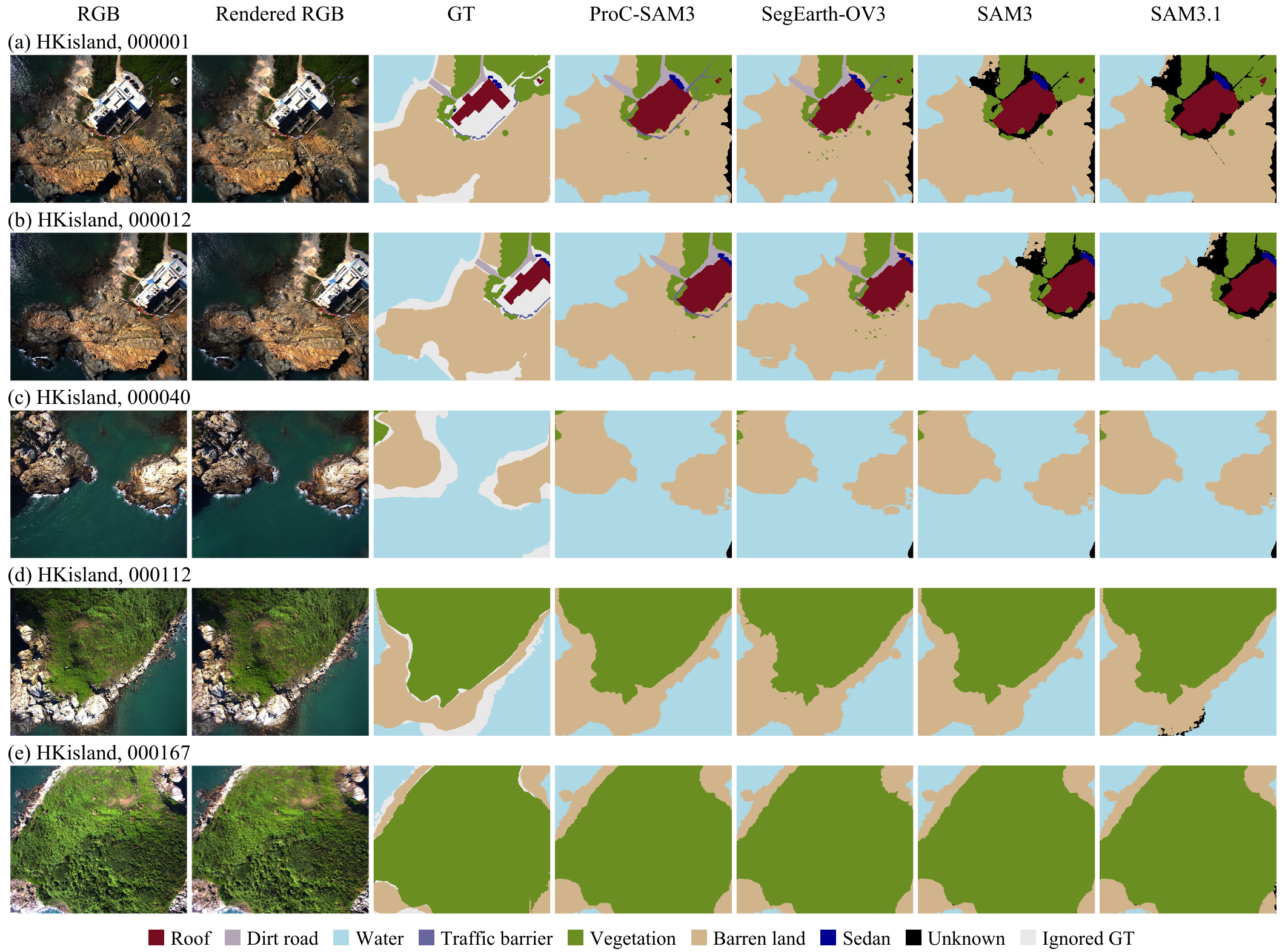}
\par\smallskip
\def\@captype{figure}
\caption{HKisland novel-view semantic rendering.}
\label{sup:novel_hkisland}
\end{minipage}}
\makeatother
\twocolumn[\suppHKTop]
\section{Incremental 3DGS Reconstruction}
\label{sup:rgb}

\begin{table}[!t]
\centering\footnotesize\renewcommand{\arraystretch}{0.82}
\setlength{\tabcolsep}{3pt}
\caption{Additional RGB reconstruction quality and resources consumption. Bold denotes the lowest LPIPS in each scene.}
\label{sup:rgb_resources}
\begin{tabular*}{\linewidth}{@{\extracolsep{\fill}}lccc@{}}
\toprule
\multicolumn{4}{c}{UDD}\\
Method & LPIPS$\downarrow$ & Model (MiB) & Peak VRAM (GiB)\\
\midrule
On-the-Fly GS~\cite{ontheflygs} & 0.4551 & 530.2 & 16.01\\
A-TDOM~\cite{atdom} & 0.5107 & 106.8 & 3.33\\
On-the-fly NVS~\cite{ontheflynvs} & 0.4537 & 3673.0 & 14.04\\
Ours & \textbf{0.3519} & 1691.2 & 11.13\\
\midrule
\multicolumn{4}{c}{HKisland}\\
Method & LPIPS$\downarrow$ & Model (MiB) & Peak VRAM (GiB)\\
\midrule
On-the-Fly GS~\cite{ontheflygs} & 0.3260 & 239.5 & 5.43\\
A-TDOM~\cite{atdom} & 0.3183 & 237.1 & 2.66\\
On-the-fly NVS~\cite{ontheflynvs} & 0.3344 & 382.3 & 9.27\\
Ours & \textbf{0.2767} & 757.8 & 10.67\\
\bottomrule
\end{tabular*}
\end{table}

To comprehensively evaluate the geometric reconstruction backends, all four methods are provided with identical RGB images, SfM poses, and camera intrinsics. Reconstruction quality is evaluated independently of semantic inference and TDOM generation, using a single 24-GB RTX 4090.
\par
Table~\ref{sup:rgb_resources} reports the quantitative metrics, including LPIPS averaged over all registered views (computed using AlexNet v0.1), model size, and peak GPU memory allocated during reconstruction. Note that the reported model sizes include parent Gaussians for our method and anchor points for On-the-fly NVS. Our method achieves the lowest LPIPS on both datasets, indicating superior rendering fidelity, while maintaining a moderate model size and memory footprint.

Training schedules are standardized where applicable: Gaussian On-the-Fly Splatting~\cite{ontheflygs} and A-TDOM~\cite{atdom} use 2,000 initialization iterations, followed by 100 local and 100 global iterations per incoming image, and 4,000 final iterations. Our method follows the hierarchical schedule detailed in the main paper. On-the-fly NVS~\cite{ontheflynvs} initializes with eight images, optimizes for 30 iterations per incoming image, and treats shared SfM poses as fixed cameras. A-TDOM employs its triangle mask with ten samples per triangle and a gradient threshold of 0.1. 
\par
\begin{figure*}[!t]
\centering\begin{minipage}[t]{\columnwidth}\centering\vspace{0pt}
\includegraphics[width=\linewidth]{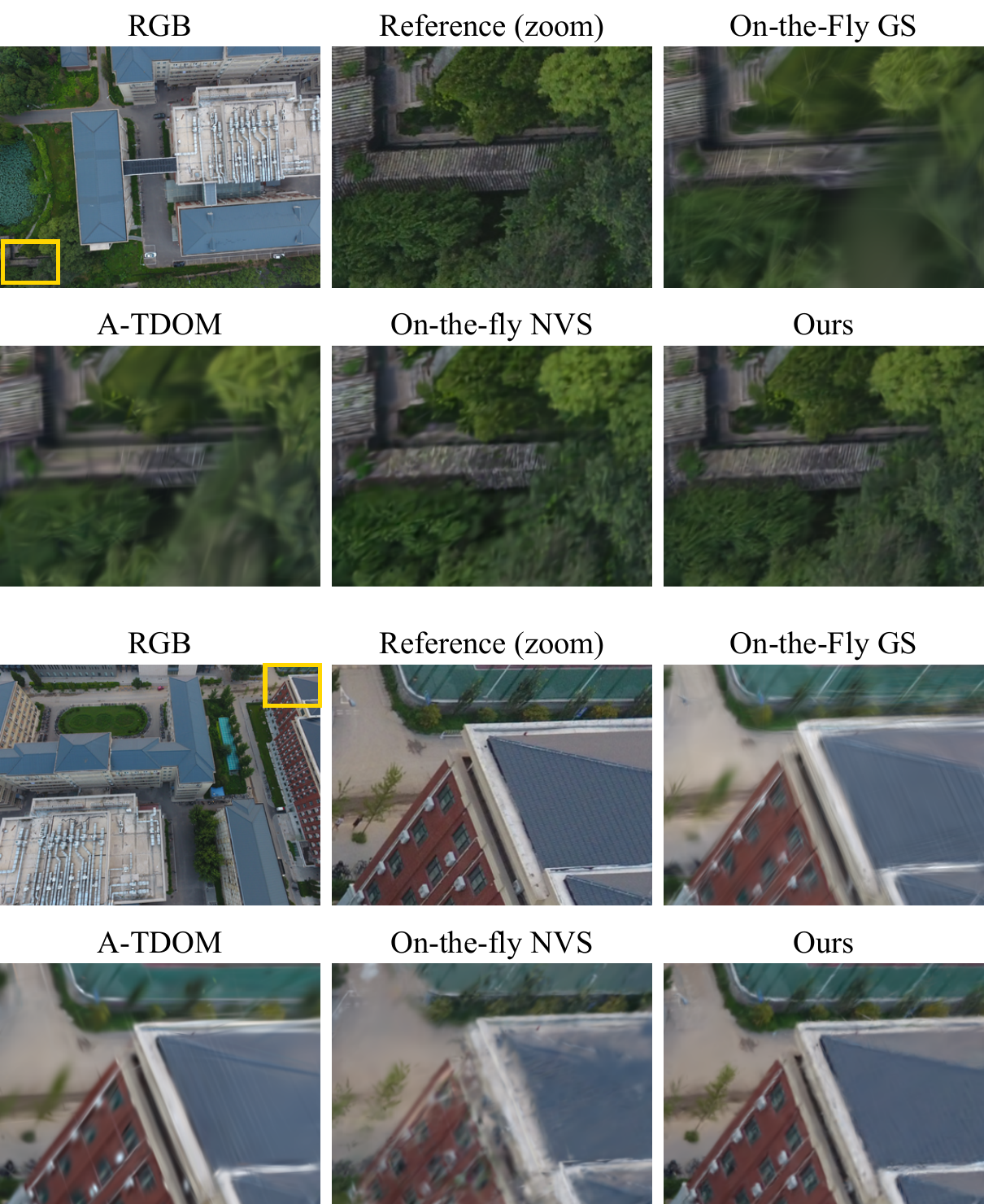}
\caption{UDD RGB reconstruction with enlarged roof textures and building edges. Yellow boxes locate the enlarged regions.}
\label{sup:rgb_udd}
\end{minipage}\hfill\begin{minipage}[t]{\columnwidth}\centering\vspace{0pt}
\includegraphics[width=\linewidth]{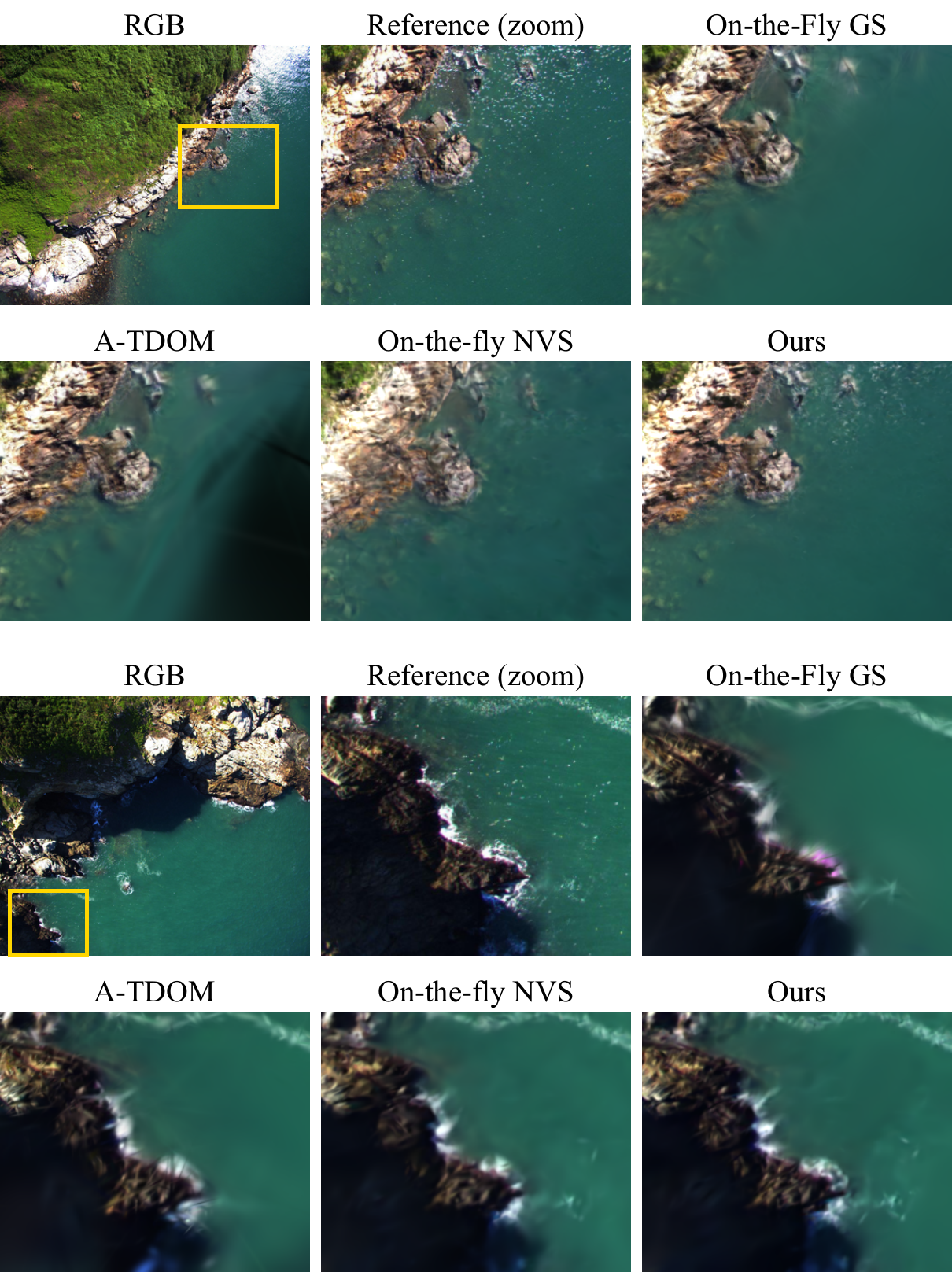}
\caption{HKisland RGB reconstruction with two enlarged shoreline regions. All four methods use the same input images and SfM poses.}
\label{sup:rgb_hkisland}
\end{minipage}
\end{figure*}

Qualitative comparisons at identical viewpoints are presented in Figures~\ref{sup:rgb_udd} and~\ref{sup:rgb_hkisland}. The enlarged regions highlight that our method preserves sharper roof textures and crisper building edges on UDD, as well as finer shoreline details on HKisland, compared to the baselines.

The reported reconstruction FPS encompasses model construction, incremental optimization, final refinement (where applicable), and model serialization. SfM and post-training evaluation are excluded from this timing.

\begin{table*}[!t]
\centering\footnotesize\setlength{\tabcolsep}{3pt}
\renewcommand{\arraystretch}{0.87}
\caption{Complete TDOM mIoU (\%). Offline methods are evaluated only at completion.}
\label{sup:tdom_full}
\begin{tabularx}{\textwidth}{@{}>{\raggedright\arraybackslash}p{.22\textwidth}>{\raggedright\arraybackslash}p{.16\textwidth}*{4}{>{\centering\arraybackslash}X}@{}}
\toprule
2D model & Method & 25\% & 50\% & 75\% & 100\%\\
\midrule
\addlinespace[3pt]
\multicolumn{6}{c}{\textbf{Phantom3}}\\
\addlinespace[2pt]
\multirow{2}{*}{ProC-SAM3} & Ours & 71.43 & 76.29 & 76.22 & 78.15\\
 & Direct 2D & 53.05 & 60.92 & 63.41 & 67.56\\
\multirow{2}{*}{SegEarth-OV3} & Ours & 65.95 & 67.41 & 68.58 & 69.53\\
 & Direct 2D & 39.63 & 46.59 & 53.61 & 58.12\\
\multirow{2}{*}{SAM3} & Ours & 66.29 & 69.05 & 68.25 & 70.69\\
 & Direct 2D & 50.53 & 59.10 & 59.89 & 62.92\\
\multirow{2}{*}{SAM3.1} & Ours & 60.53 & 60.41 & 56.65 & 60.51\\
 & Direct 2D & 48.04 & 49.15 & 52.45 & 51.06\\
\midrule
\multicolumn{2}{@{}l}{Semantic Gaussians~\cite{semanticgaussians}} & --- & --- & --- & 23.25\\
\multicolumn{2}{@{}l}{Feature 3DGS~\cite{feature3dgs}} & --- & --- & --- & 21.39\\
\midrule
\addlinespace[3pt]
\multicolumn{6}{c}{\textbf{SHHY}}\\
\addlinespace[2pt]
\multirow{2}{*}{ProC-SAM3} & Ours & 68.91 & 72.65 & 70.49 & 71.71\\
 & Direct 2D & 52.84 & 57.75 & 56.89 & 57.99\\
\multirow{2}{*}{SegEarth-OV3} & Ours & 63.73 & 67.12 & 66.94 & 67.74\\
 & Direct 2D & 46.17 & 51.19 & 51.82 & 54.29\\
\multirow{2}{*}{SAM3} & Ours & 58.12 & 61.21 & 59.48 & 60.89\\
 & Direct 2D & 47.75 & 51.38 & 49.11 & 49.28\\
\multirow{2}{*}{SAM3.1} & Ours & 47.36 & 49.19 & 48.55 & 50.40\\
 & Direct 2D & 38.41 & 40.58 & 40.85 & 43.11\\
\midrule
\multicolumn{2}{@{}l}{Semantic Gaussians~\cite{semanticgaussians}} & --- & --- & --- & 36.05\\
\multicolumn{2}{@{}l}{Feature 3DGS~\cite{feature3dgs}} & --- & --- & --- & 36.08\\
\bottomrule
\end{tabularx}
\end{table*}
\begin{figure*}[!t]
\centering
\includegraphics[width=.985\textwidth]{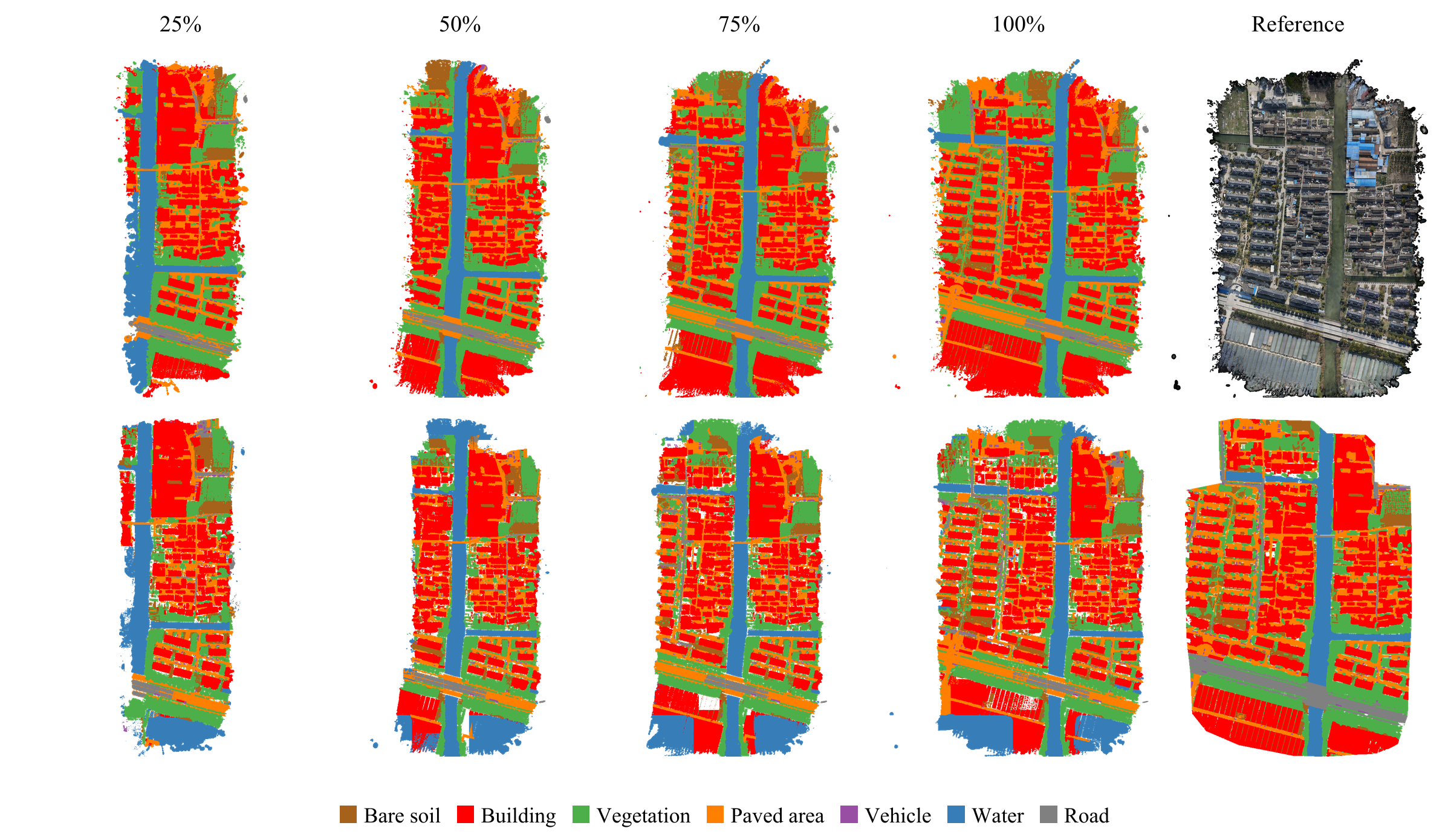}
\caption{SHHY progressive semantic TDOMs using ProC-SAM3. Top: Ours. Bottom: Direct 2D. Right: final RGB TDOM and GT.}
\label{sup:shhy}
\end{figure*}

\section{Progressive Semantic Orthographic Mapping Results}
\label{sup:tdom}
Our method fundamentally differs from Direct 2D by fusing image labels in 3D space before orthographic rendering, whereas Direct 2D directly segments the intermediate 2D RGB TDOM at each stage. To ensure a fair comparison, we compare the two approaches using the same segmentation model and text prompts. At each progressive stage, the final manually annotated semantic TDOM is resampled onto the current grid via nearest-neighbor interpolation, and both methods are evaluated over the identical observed region.

As detailed in Table~\ref{sup:tdom_full}, our method consistently achieves superior mIoU compared to Direct 2D across all four progressive stages, on both datasets, and with all four segmentation models. This significant margin stems from our 3D multi-view fusion, which effectively mitigates the severe label bleeding and misalignment suffered by Direct 2D due to incomplete geometry in early stages. Figure~\ref{sup:shhy} visually corroborates this on  the SHHY dataset, where our method produces much cleaner boundaries even at the 25\% stage.

\begin{figure*}[p]
\centering
\includegraphics[width=.735\textwidth]{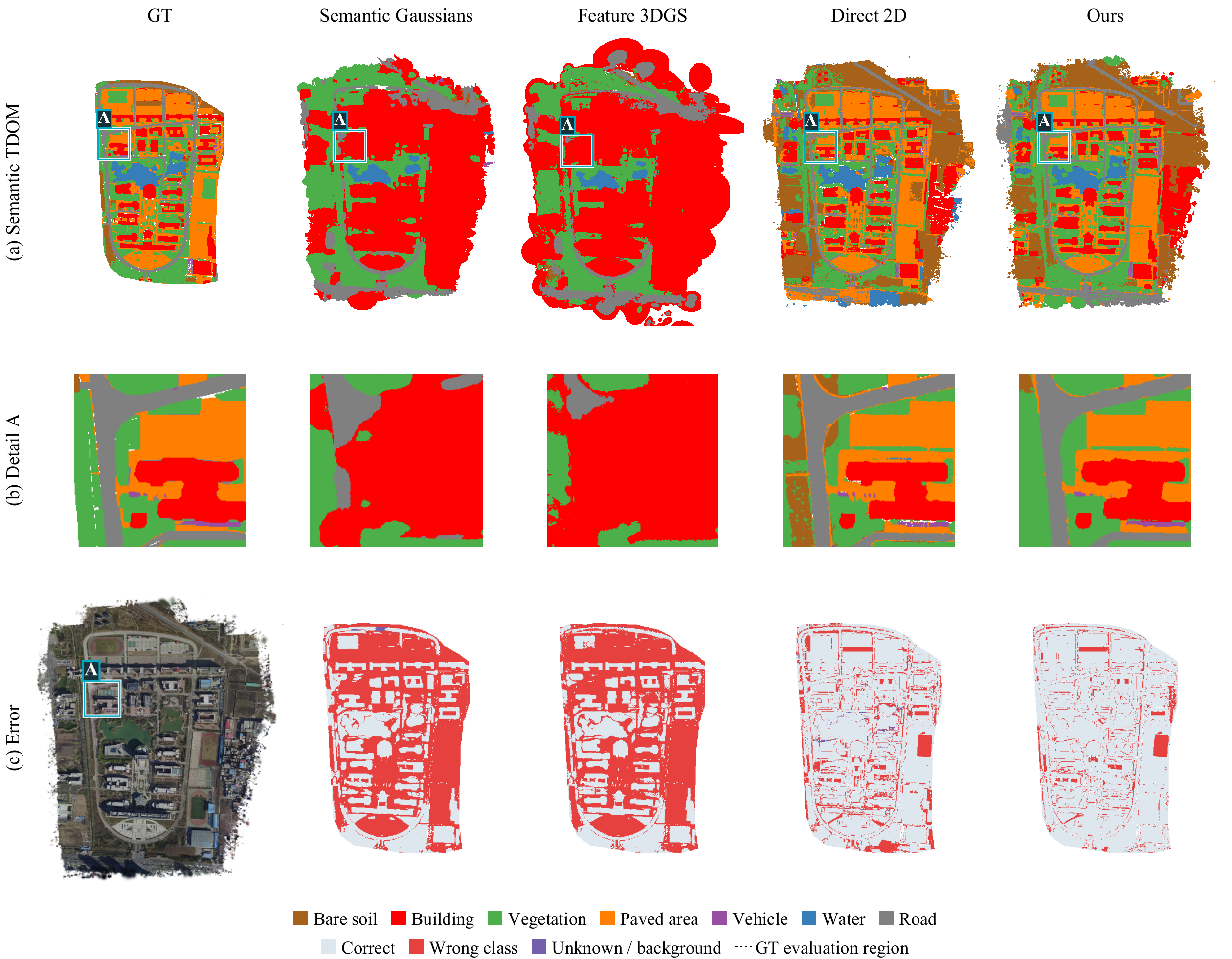}
\caption{Final semantic TDOMs on Phantom3. (a) Full maps. (b) Region A. (c) Error maps, with the RGB reference at left. Dashed outlines mark the GT evaluation region. In region A, Direct 2D assigns bare-soil labels to parts of the road and nearby vegetation. Ours better preserves the road layout and building boundaries.}
\label{sup:offline}\label{sup:error_phantom3}
\vspace{4pt}
\includegraphics[width=.735\textwidth]{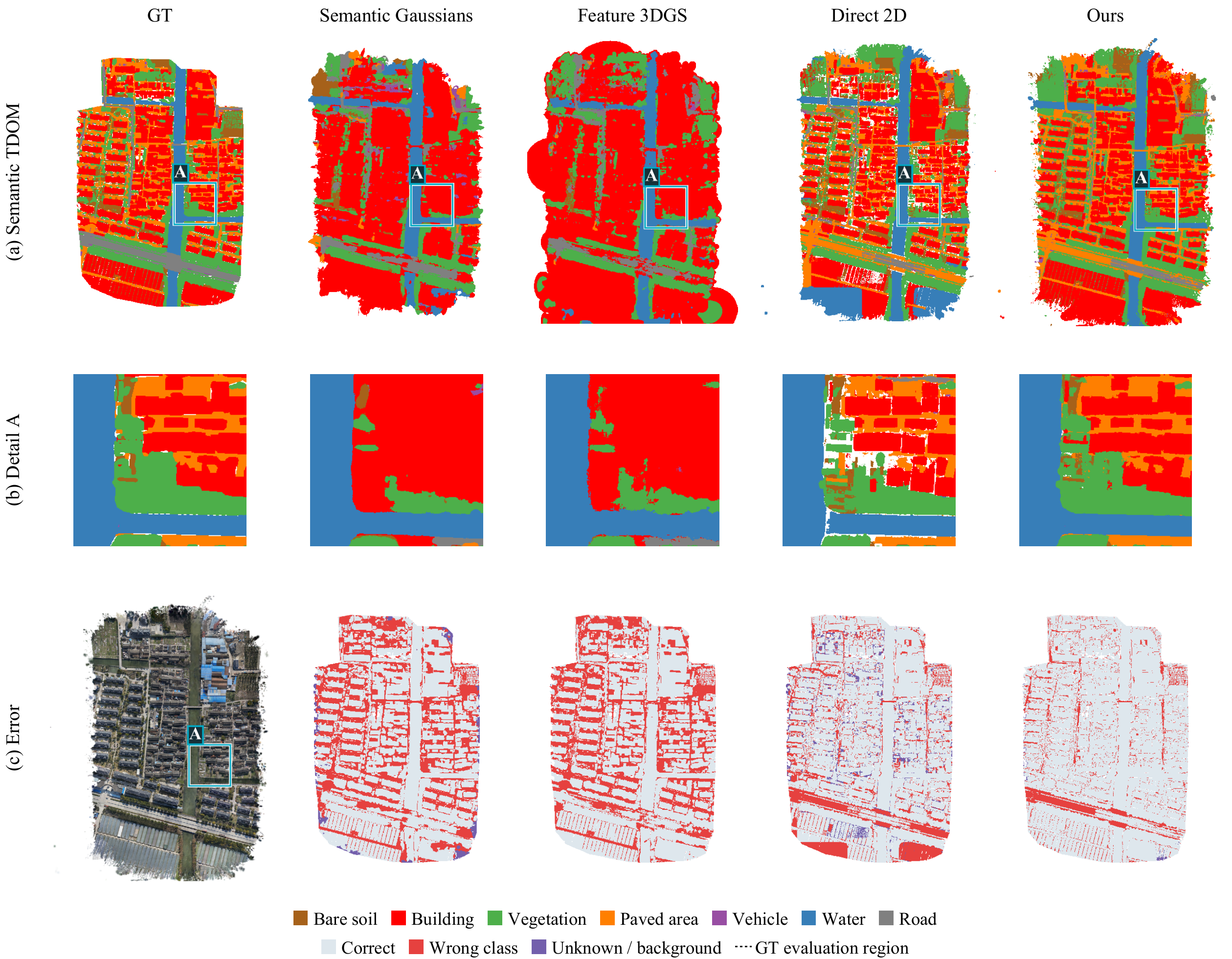}
\caption{Final semantic TDOMs on SHHY, with the same layout and error colors as Fig.~\ref{sup:error_phantom3}. In region A, the offline methods erroneously extend building labels across vegetation and paved areas. Ours better preserves the water--vegetation boundary and produces more continuous labels around buildings than Direct 2D.}
\label{sup:error_shhy}
\end{figure*}

Figures~\ref{sup:error_phantom3} and~\ref{sup:error_shhy} compare the final semantic TDOMs and error maps. Direct 2D and Ours use ProC-SAM3, while Semantic Gaussians and Feature 3DGS use LSeg.

\subsection{Refinement of Previously Mapped Regions}
\label{sup:fixed_region}
A critical advantage of online mapping is the ability to incrementally refine previously reconstructed areas as new observations arrive, rather than merely extending the map coverage. To rigorously evaluate this refinement capability, we restrict the evaluation to a fixed ground area: the region covered at all four stages within the valid GT evaluation boundary. This fixed region is shared across all segmentation models and fusion settings, with unknown predictions penalized as errors.

Table~\ref{sup:fixed_common_progression} reports the complete pipeline on this fixed region. Across all segmentation models and both datasets, mIoU at completion stage is higher than at the 25\% stage. This quantitatively demonstrates that our framework does not just ``paint'' new areas, but actively refines and corrects the semantic states of previously mapped regions through continuous multi-view fusion.

\par\medskip\noindent\begin{minipage}{\columnwidth}
\makeatletter\def\@captype{table}\makeatother
\centering\footnotesize
\renewcommand{\arraystretch}{1.3}
\caption{Progressive refinement within fixed regions (mIoU, \%).}
\label{sup:fixed_common_progression}
\begin{tabular*}{\columnwidth}{@{\extracolsep{\fill}}lcccc@{}}
\toprule
2D model & 25\% & 50\% & 75\% & 100\%\\
\midrule
\multicolumn{5}{c}{\textbf{Phantom3}}\\
ProC-SAM3 & 71.43 & 78.88 & 79.47 & 79.53\\
SegEarth-OV3 & 65.95 & 70.28 & 71.11 & 71.20\\
SAM3 & 66.29 & 71.33 & 71.50 & 71.58\\
SAM3.1 & 60.53 & 64.24 & 64.40 & 64.39\\
\midrule
\multicolumn{5}{c}{\textbf{SHHY}}\\
ProC-SAM3 & 68.89 & 74.19 & 74.18 & 74.18\\
SegEarth-OV3 & 63.75 & 67.61 & 67.62 & 67.60\\
SAM3 & 58.10 & 63.53 & 63.55 & 63.56\\
SAM3.1 & 47.34 & 51.82 & 51.78 & 51.79\\
\bottomrule
\end{tabular*}
\end{minipage}\par\medskip


\twocolumn[]\makeatletter\newcommand{\suppOfficeFigure}{%
\par\noindent\begin{minipage}{\columnwidth}\def\@captype{figure}
\vspace{-19pt}\centering
\includegraphics[width=\linewidth]{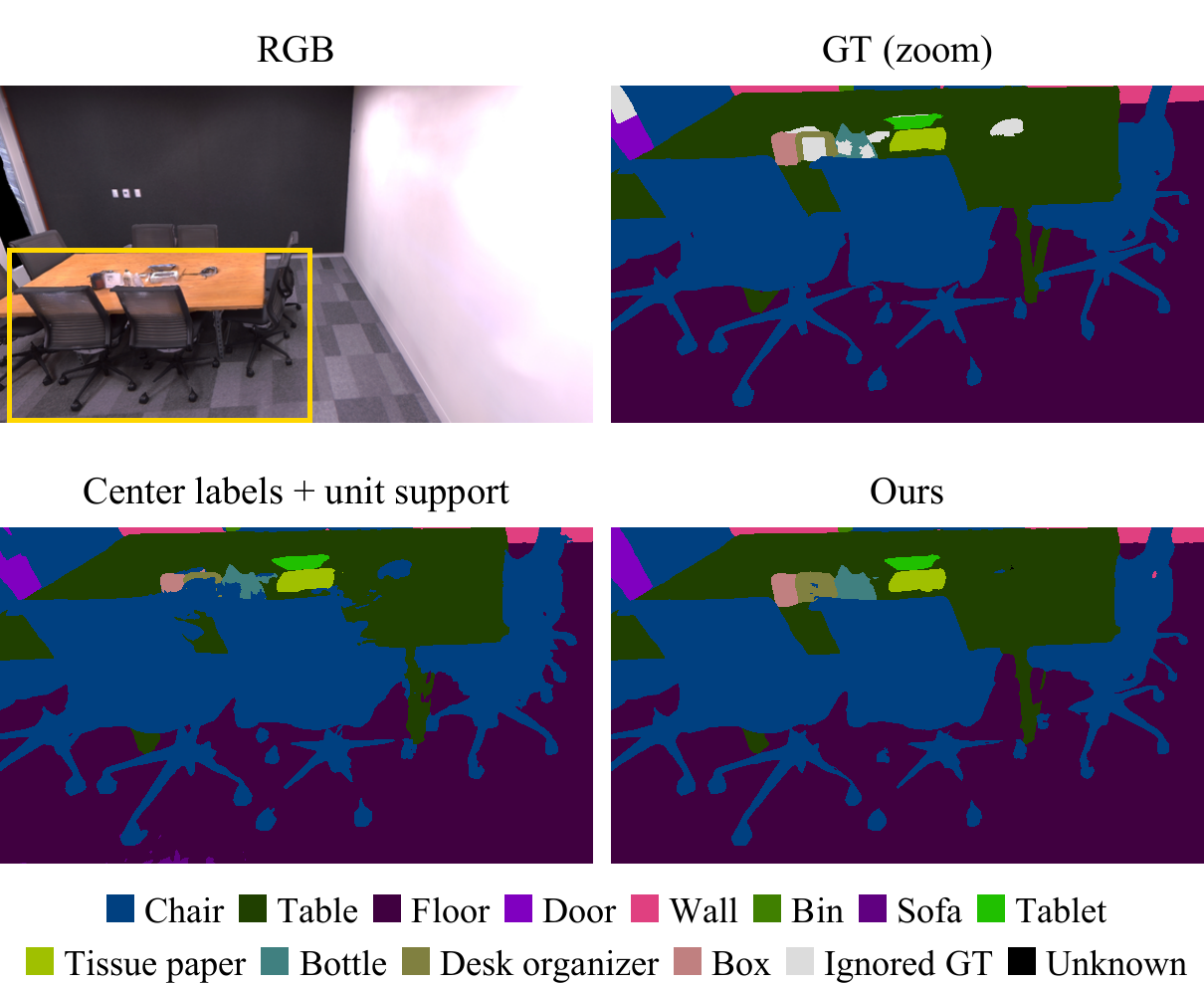}
\caption{Label transfer on Replica Office3 with GT inputs. The control uses center labels and unit support; Ours uses pixel aggregation and observation support. Yellow marks the enlarged region.}
\label{sup:ablation_transfer_visual}
\end{minipage}\par\medskip}\makeatother

\section{Ablation Studies}
\label{sup:ablations}
The following ablation studies systematically evaluate the core components of our framework: 2D-to-3D label transfer, progressive multi-view fusion, and Gaussian filtering. To isolate the impact of each component, all comparisons maintain identical reconstructed geometry, camera poses, and evaluation regions. Segmentation inputs and text prompts strictly follow the main paper.
\newcommand{\suppTransferIntro}{%
\subsection{2D-to-3D Semantic Label Transfer}
To investigate the optimal strategy for transferring 2D image labels to 3D Gaussians, we compare two label assignment methods (pixel aggregation vs.\ assigning the label at the projected Gaussian center) and two support mechanisms (observation support vs.\ unit support). The four combinations retain the same subsequent grouping, consistency weighting, and rendering.

}\Needspace{10\baselineskip}\suppTransferIntro\suppOfficeFigure
\smallskip\par\noindent\begin{minipage}{\columnwidth}\makeatletter\def\@captype{table}\makeatother
\centering\footnotesize\renewcommand{\arraystretch}{1.5}
\setlength{\tabcolsep}{2pt}

\caption{Label transfer and observation support on Replica (mean~mIoU,~\%).}
\label{sup:ablation_transfer}
\begin{tabular*}{\columnwidth}{@{\extracolsep{\fill}}lcccccc@{}}
\toprule
\shortstack{Label\\transfer} & Support & GT & \shortstack{ProC-\\SAM3} & \shortstack{SegEarth-\\OV3} & SAM3 & SAM3.1\\
\midrule
\multirow{2}{*}{Center labels} & Unit & 86.94 & 66.04 & 67.21 & 65.71 & 64.17\\
 & Ours & 88.13 & 67.36 & 68.14 & 67.34 & \textbf{66.45}\\
\multirow{2}{*}{Pixel aggregation} & Unit & 87.99 & 66.21 & 67.84 & 64.62 & 61.99\\
 & Ours & \textbf{88.82} & \textbf{67.39} & \textbf{68.43} & \textbf{67.45} & 66.19\\
\bottomrule
\end{tabular*}
\end{minipage}\par\medskip
%
%

Table~\ref{sup:ablation_transfer} reports the mean mIoU across the eight Replica scenes using GT labels and predictions from all four segmentation models. Combining pixel aggregation with observation support improves mean mIoU over the baseline. Specifically, it improves the Replica mean by 1.88 percentage points with GT inputs, and by 1.22--2.02 points with predicted inputs, compared to the baseline of center labels with unit support. As visualized in Figure~\ref{sup:ablation_transfer_visual}, this combination effectively prevents chair labels from erroneously spreading across the table in Office3.

\begin{figure}[!t]
\centering
\includegraphics[width=\linewidth]{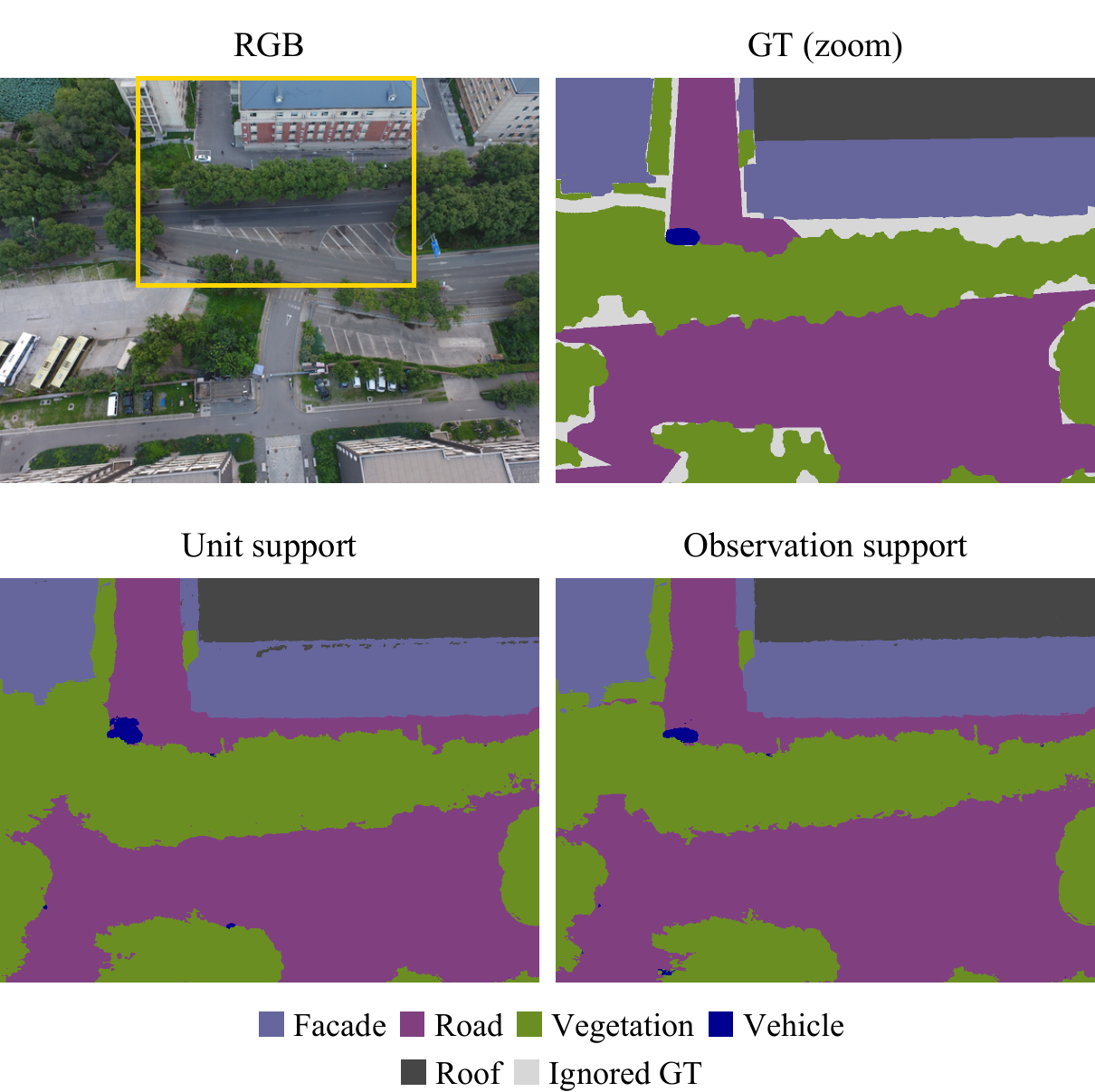}
\caption{Observation support on a novel UDD view with ProC-SAM3 inputs. The control assigns unit support to every valid observation. Yellow marks the enlarged region.}
\label{sup:ablation_support_visual}
\par\medskip
\gdef\suppSupportText{%
Extending this to UAV scenes, Table~\ref{sup:ablation_support} evaluates observation support on UDD and HKisland using novel-view rendering. Replacing unit support with observation support improves mIoU in all eight comparisons, consistently suppressing incorrect label assignments (e.g., roof labels bleeding onto building facades, as shown in Figure~\ref{sup:ablation_support_visual}).

}
\smallskip\par\noindent\begin{minipage}{\columnwidth}\makeatletter\def\@captype{table}\makeatother
\centering\footnotesize\renewcommand{\arraystretch}{1.1}
\caption{Observation support on UAV scenes (mIoU, \%).}
\label{sup:ablation_support}
\setlength{\tabcolsep}{3pt}\begin{tabularx}{\columnwidth}{@{}l*{4}{>{\centering\arraybackslash}X}@{}}
\toprule
\multirow{2}{*}{2D model} & \multicolumn{2}{c}{UDD} & \multicolumn{2}{c}{HKisland}\\
\cmidrule(lr){2-3}\cmidrule(l){4-5}
 & Unit & Ours & Unit & Ours\\
\midrule
ProC-SAM3 & 78.50 & \textbf{80.56} & 83.92 & \textbf{84.82}\\
SegEarth-OV3 & 77.04 & \textbf{78.43} & 76.91 & \textbf{77.21}\\
SAM3 & 72.35 & \textbf{77.30} & 64.61 & \textbf{65.28}\\
SAM3.1 & 68.23 & \textbf{75.54} & 64.51 & \textbf{65.50}\\
\bottomrule
\end{tabularx}
\end{minipage}\par\smallskip\end{figure}
\par
\suppSupportText


\par
Furthermore, to evaluate the role of visibility in label transfer, the compositing weight $w_{ig}(u)=\alpha_{ig}(u)T_{ig}(u)$ is replaced by $\alpha_{ig}(u)$, effectively disabling occlusion handling.\par
\begin{figure}[!t]
\centering
\includegraphics[width=\linewidth]{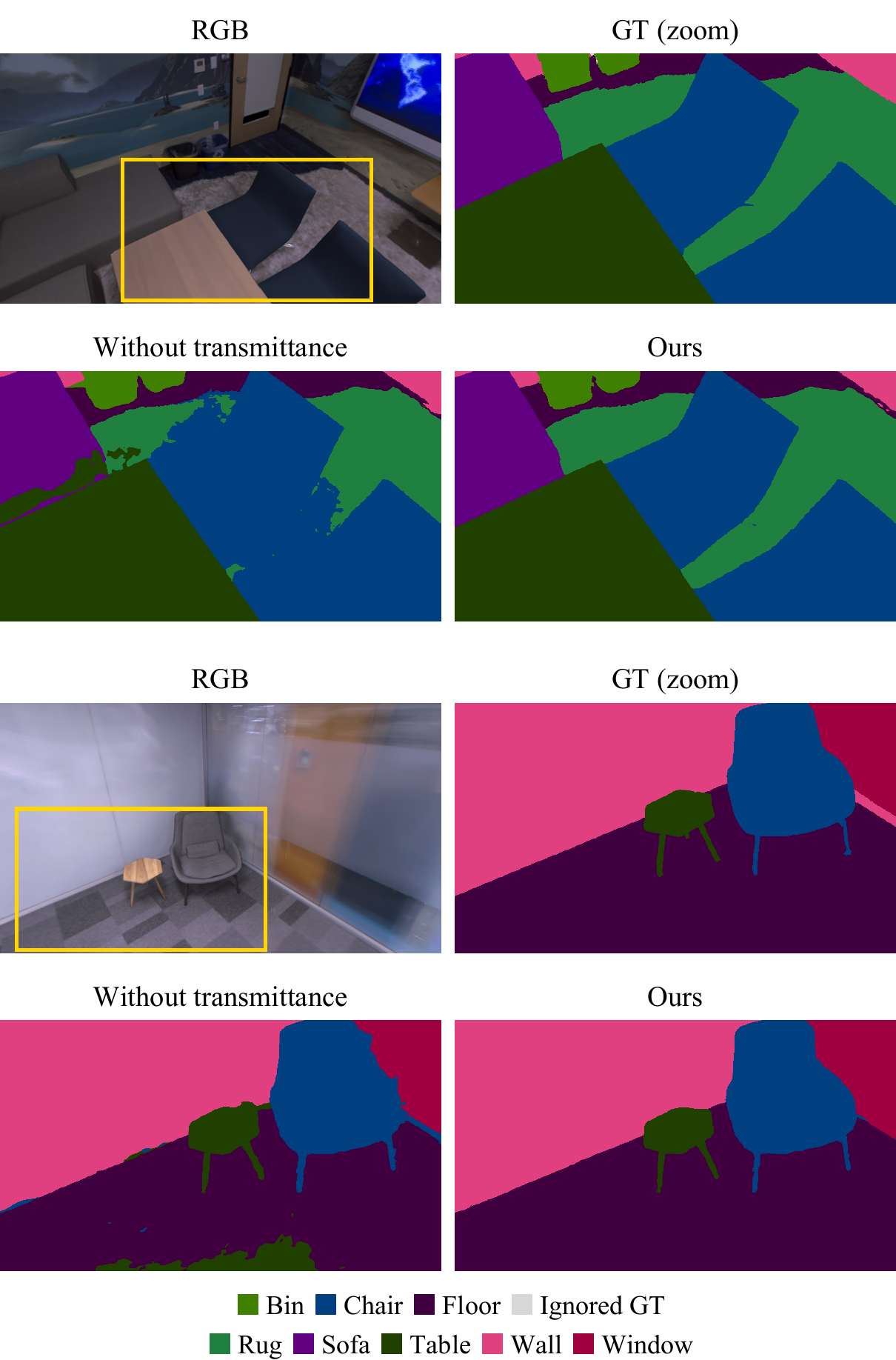}
\caption{Compositing weights for label transfer with SAM3.1 inputs. Top: Replica Office0. Bottom: Office4. Yellow marks the enlarged regions.}
\label{sup:ablation_compositing_visual}
\end{figure}

\Needspace{4\baselineskip}Table~\ref{sup:ablation_compositing} shows that transmittance-aware transfer consistently improves mIoU across all inputs, yielding gains of 1.64--3.14 percentage points for predicted labels. This supports weighting image labels by each Gaussian's visible contribution for preventing foreground labels from corrupting background geometry.\newcommand{\suppChairNote}{Figure~\ref{sup:ablation_compositing_visual} illustrates the resulting sharper separation between chairs, tables, and the floor.}

\par\medskip\noindent\begin{minipage}{\columnwidth}
\makeatletter\def\@captype{table}\makeatother
\centering\footnotesize\renewcommand{\arraystretch}{1.0}
\caption{Compositing weights for label transfer on Replica (mean~mIoU,~\%).}
\label{sup:ablation_compositing}
\begin{tabular*}{\columnwidth}{@{\extracolsep{\fill}}lcc@{}}
\toprule
Input & Without transmittance & Ours\\
\midrule
GT & 86.65 & \textbf{88.82}\\
ProC-SAM3 & 65.30 & \textbf{67.39}\\
SegEarth-OV3 & 66.79 & \textbf{68.43}\\
SAM3 & 64.59 & \textbf{67.45}\\
SAM3.1 & 63.04 & \textbf{66.19}\\
\bottomrule
\end{tabular*}
\end{minipage}\par\medskip
\suppChairNote

\begin{figure*}[!t]
\centering\begin{minipage}[t]{\columnwidth}\centering
\includegraphics[width=\linewidth]{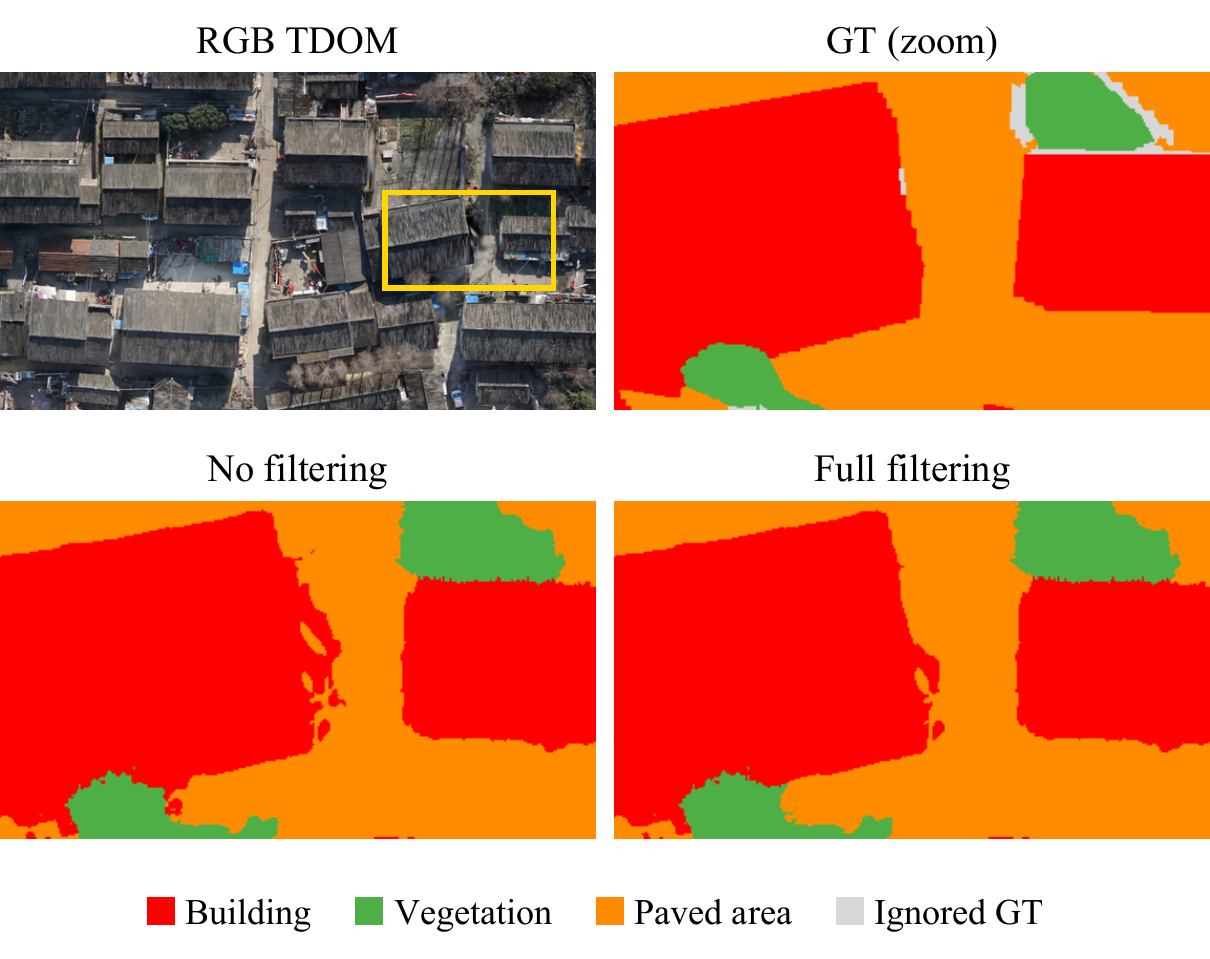}
\caption{Gaussian filtering on SHHY at the 25\% stage with ProC-SAM3 inputs. Yellow marks the enlarged region on the RGB reference.}
\label{sup:ablation_filter_shhy_visual}
\end{minipage}\hfill\begin{minipage}[t]{\columnwidth}\centering
\includegraphics[width=\linewidth]{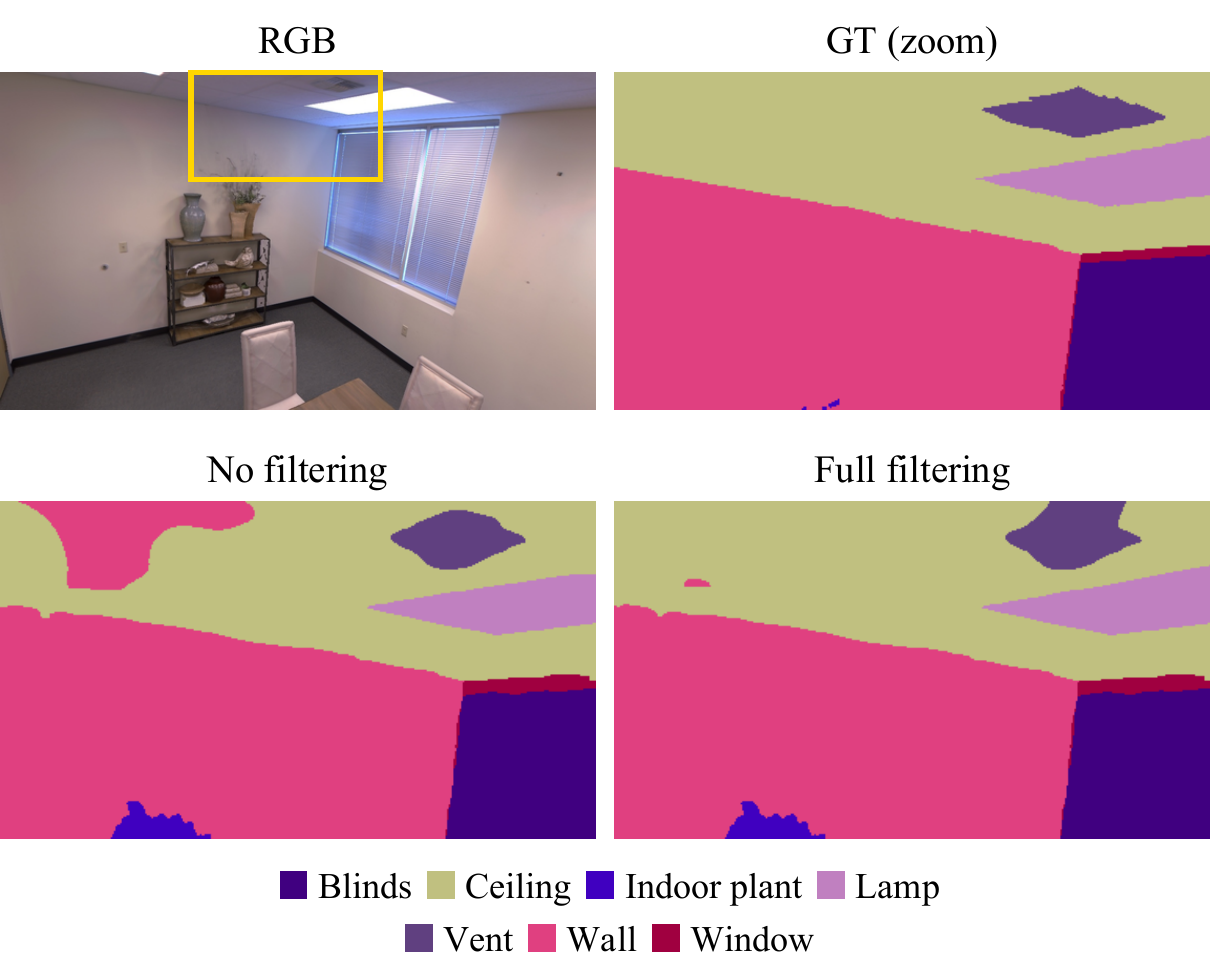}
\caption{Gaussian filtering on Replica Room2 with ProC-SAM3 inputs. Yellow marks the enlarged region.}
\label{sup:ablation_filter_visual}
\end{minipage}\end{figure*}

\subsection{Multi-view Semantic Fusion for Evolving 3DGS}
To disentangle the contributions of view grouping and consistency weighting in multi-view fusion, we evaluate their four combinations using identical ProC-SAM3 inputs on Phantom3 and SHHY. Without grouping, semantic observations are accumulated sequentially per view; without consistency weighting, $\rho_g=1$. The joint effect is additionally evaluated on Replica Office4 with all four segmentation models, comparing the complete method with per-view accumulation without consistency weighting.

\begin{table}[!t]
\makeatletter\def\@captype{table}\makeatother
\centering\footnotesize
\renewcommand{\arraystretch}{1.5}
\caption{Joint evaluation of grouping and consistency weighting (mIoU, \%).}
\label{sup:ablation_fusion}\label{sup:ablation_fusion_office4}
\begin{tabular*}{\columnwidth}{@{\extracolsep{\fill}}cccc@{}}
\toprule
\multicolumn{4}{c}{Progressive TDOM: four-stage mean}\\
Grouping & Consistency & Phantom3 & SHHY\\
\midrule
No & No & 74.56 & 69.28\\
No & Yes & 75.32 & 70.64\\
Yes & No & 74.52 & 69.80\\
Yes & Yes & \textbf{75.52} & \textbf{70.94}\\
\bottomrule
\end{tabular*}
\par\smallskip
\begin{tabular*}{\columnwidth}{@{\extracolsep{\fill}}lcc@{}}
\toprule
\multicolumn{3}{c}{Replica Office4: complete scene sequence}\\
2D model & Per-view (no consistency) & Ours\\
\midrule
ProC-SAM3 & 64.02 & \textbf{64.31}\\
SegEarth-OV3 & 66.21 & \textbf{67.55}\\
SAM3 & 69.69 & \textbf{70.53}\\
SAM3.1 & 69.41 & \textbf{70.19}\\
\bottomrule
\end{tabular*}
\end{table}
\Needspace{10\baselineskip}
Table~\ref{sup:ablation_fusion} demonstrates that the complete fusion strategy yields the highest four-stage mean mIoU on both UAV datasets. Consistency weighting provides the most substantial gain by suppressing geometrically inconsistent observations, while view grouping further refines the results by aggregating redundant information from highly overlapping views. The complete method also consistently improves mIoU across all four segmentation models on Replica Office4 (Table~\ref{sup:ablation_fusion_office4}).


\par
Further isolating the effect of consistency weighting (Table~\ref{sup:fixed_common_consistency}), we observe significant improvements in both novel-view rendering on HKisland and fixed-region TDOM completion on Phantom3 and SHHY. This validates that our consistency mechanism effectively filters out outlier semantic predictions caused by occlusions or depth errors.

\par\medskip\noindent\begin{minipage}{\columnwidth}
\makeatletter\def\@captype{table}\makeatother
\centering\footnotesize\renewcommand{\arraystretch}{1.35}
\caption{Consistency weighting with ProC-SAM3 inputs (mIoU, \%).}
\label{sup:fixed_common_consistency}
\begin{tabular*}{\columnwidth}{@{\extracolsep{\fill}}lcc@{}}
\toprule
Dataset & Without consistency & Ours\\
\midrule
\multicolumn{3}{c}{Novel-view rendering}\\
HKisland & 80.44 & \textbf{84.82}\\
\midrule
\multicolumn{3}{c}{Fixed-region TDOM at completion}\\
Phantom3 & 77.55 & \textbf{79.53}\\
SHHY & 72.62 & \textbf{74.18}\\
\bottomrule
\end{tabular*}
\end{minipage}\par\medskip

\par
\subsection{Gaussian Filtering}
To verify whether Gaussian filtering reduces label spreading in orthographic rendering, we compare the full filtering strategy  against a no-filtering baseline, keeping the underlying Gaussian geometry and semantic states identical. Phantom3 and SHHY are evaluated at all four stages using ProC-SAM3 and SegEarth-OV3; unknown predictions are counted as errors.
\Needspace{12\baselineskip}
On SHHY at the 25\% stage, filtering excludes 1,187 out of 4.24 million Gaussians but significantly improves the Building IoU with both models (Table~\ref{sup:ablation_filter}). As shown in Figure~\ref{sup:ablation_filter_shhy_visual}, this effectively suppresses building labels from erroneously spreading into the paved areas between adjacent roofs.

Similarly, on Replica Room2, filtering improves full-scene mIoU across all segmentation models and boosts Ceiling IoU by 1.12--1.15 percentage points. Figure~\ref{sup:ablation_filter_visual} visually confirms that filtering removes spurious wall labels from the ceiling while preserving fine structures like vents and windows, proving its effectiveness in maintaining sharp semantic boundaries.


\par\medskip\noindent\begin{minipage}{\columnwidth}
\makeatletter\def\@captype{table}\makeatother
\centering\footnotesize\renewcommand{\arraystretch}{1.22}
\setlength{\tabcolsep}{2pt}
\caption{Gaussian filtering on SHHY and Replica Room2 (\%).}
\label{sup:ablation_filter}
\begin{tabularx}{\columnwidth}{@{}l*{4}{>{\centering\arraybackslash}X}@{}}
\toprule
\multicolumn{5}{c}{SHHY: 25\% stage, orthographic rendering}\\
\multirow{2}{*}{2D model} & \multicolumn{2}{c}{mIoU} & \multicolumn{2}{c}{Building IoU}\\
\cmidrule(lr){2-3}\cmidrule(l){4-5}
 & No filter & Full & No filter & Full\\
\midrule
ProC-SAM3 & 68.35 & \textbf{68.91} & 85.91 & \textbf{88.39}\\
SegEarth-OV3 & 63.61 & \textbf{63.73} & 83.66 & \textbf{85.95}\\
\bottomrule
\end{tabularx}
\par\smallskip
\begin{tabularx}{\columnwidth}{@{}l*{4}{>{\centering\arraybackslash}X}@{}}
\toprule
\multicolumn{5}{c}{Replica Room2: observed-view rendering}\\
\multirow{2}{*}{2D model} & \multicolumn{2}{c}{mIoU} & \multicolumn{2}{c}{Ceiling IoU}\\
\cmidrule(lr){2-3}\cmidrule(l){4-5}
 & No filter & Full & No filter & Full\\
\midrule
ProC-SAM3 & 71.50 & \textbf{71.93} & 85.89 & \textbf{87.03}\\
SegEarth-OV3 & 76.57 & \textbf{77.07} & 85.85 & \textbf{87.00}\\
SAM3 & 71.77 & \textbf{72.19} & 82.36 & \textbf{83.48}\\
SAM3.1 & 71.37 & \textbf{71.81} & 82.33 & \textbf{83.46}\\
\bottomrule
\end{tabularx}
\end{minipage}\par\medskip

\FloatBarrier
\section{Class Definitions and Text Prompts}
\label{sup:prompts}
For a consistent comparison of semantic reconstruction, all four segmentation models use the same text prompts within each scene. The tables below give the evaluated classes and their actual queries. Queries in the same row refer to one class. Semicolons separate individual queries.

\begingroup\footnotesize

\setlength{\tabcolsep}{2pt}
\renewcommand{\arraystretch}{1.28}
\Needspace{10\baselineskip}
\subsection{UAV scenes}
The prompts for UDD M1 and HKisland are listed in Tables~\ref{sup:udd_prompts} and~\ref{sup:hk_prompts}. UDD evaluates facade, road, vegetation, vehicle, and roof. HKisland evaluates the seven classes listed below.
\par\medskip\noindent\begin{minipage}{\columnwidth}
\makeatletter\def\@captype{table}\makeatother
\centering\footnotesize
\caption{UDD M1 class prompts.}
\label{sup:udd_prompts}
\begin{tabularx}{\columnwidth}{@{}>{\centering\arraybackslash}p{.22\columnwidth}>{\raggedright\arraybackslash}X@{}}
\toprule
Class & Text prompts\\
\midrule
facade & building facade ; building wall\\
road & road ; asphalt road\\
vegetation & trees ; grass\\
vehicle & car ; truck ; bus\\
roof & building rooftop\\
\bottomrule
\end{tabularx}
\end{minipage}\par\medskip
\par\medskip\noindent\begin{minipage}{\columnwidth}
\makeatletter\def\@captype{table}\makeatother
\centering\footnotesize
\caption{HKisland class prompts.}
\label{sup:hk_prompts}
\begin{tabularx}{\columnwidth}{@{}>{\centering\arraybackslash}p{.22\columnwidth}>{\raggedright\arraybackslash}X@{}}
\toprule
Class & Text prompts\\
\midrule
roof & roof ; building\\
dirt road & unmarked road\\
water & water\\
traffic barrier & fence ; railing\\
vegetation & vegetation\\
barren land & rocky ground\\
sedan & sedan ; car\\
\bottomrule
\end{tabularx}
\end{minipage}\par\medskip

Phantom3 and SHHY share the prompts in Table~\ref{sup:tdom_prompts}. The seven evaluated map classes correspond to bare soil, building, vegetation, paved area, vehicle, water, and road. The background query is used for segmentation and excluded from the seven-class evaluation.
\par\medskip\noindent\begin{minipage}{\columnwidth}
\makeatletter\def\@captype{table}\makeatother
\centering\footnotesize
\caption{Shared prompts for Phantom3 and SHHY.}
\label{sup:tdom_prompts}
\begin{tabularx}{\columnwidth}{@{}>{\centering\arraybackslash}p{.22\columnwidth}>{\raggedright\arraybackslash}X@{}}
\toprule
Class & Text prompts\\
\midrule
background & background\\
bare\_soil & bare\_soil ; bare soil ; barren ; exposed earth\\
building & building ; roof ; house\\
vegetation & vegetation\\
paved\_area & paved\_area ; pavement ; paved area ; concrete surface\\
vehicle & vehicle ; car\\
water & water ; river ; lake\\
road & road ; asphalt road ; traffic lane\\
\bottomrule
\end{tabularx}
\end{minipage}\par\medskip

The Replica tables below retain the scene-specific queries and original GT label IDs.

\Needspace{14\baselineskip}
\subsection{room0}
\tablecaption{room0 label mapping and actual prompts.}
\tablefirsthead{\toprule GT ID & Class & Queries\\\midrule}
\tablehead{\multicolumn{3}{l}{room0 (continued)}\\\toprule GT ID & Class & Queries\\\midrule}
\tabletail{\bottomrule}
\tablelasttail{\bottomrule}
\begin{supertabular}{@{}>{\centering\arraybackslash}p{.11\columnwidth}>{\centering\arraybackslash}p{.20\columnwidth}>{\raggedright\arraybackslash}p{\dimexpr.69\columnwidth-4\tabcolsep\relax}@{}}
3 & basket & basket ; storage basket ; wicker basket\\
11 & blanket & blanket ; a folded or draped fabric blanket\\
12 & blinds & blinds ; horizontal slatted window blinds\\
13 & book & book ; a book with a paper cover\\
18 & cabinet & cabinet ; a cabinet with doors and drawers\\
19 & candle & candle ; candle in a holder ; pillar candle\\
20 & chair & chair ; an upholstered lounge armchair\\
29 & cushion & cushion ; a small decorative pillow on a sofa\\
31 & ceiling & ceiling ; the overhead ceiling of the room\\
37 & door & door ; a door panel in a doorway\\
40 & floor & floor ; the floor surface under the furniture\\
44 & indoor-plant & indoor-plant ; houseplant ; foliage plant\\
47 & lamp & lamp ; an indoor lamp or ceiling light fixture\\
59 & picture & picture ; a framed picture hanging on the wall\\
60 & pillar & pillar ; support column ; structural pillar\\
63 & plant-stand & plant-stand ; decorative tray ; shallow decorative bowl\\
64 & plate & plate ; serving tray ; decorative platter\\
65 & pot & pot ; ceramic flowerpot ; empty plant pot\\
76 & sofa & sofa ; an upholstered couch with a backrest\\
78 & stool & stool ; a small stool without a backrest\\
79 & switch & switch ; wall switch ; light switch plate\\
80 & table & table ; a table with a flat top and legs\\
91 & vase & vase ; ceramic vase ; flower vase\\
92 & vent & vent ; ceiling air diffuser ; HVAC vent\\
93 & wall & wall ; the vertical interior wall surface of the room\\
95 & wall-plug & wall-plug ; power outlet ; wall socket\\
97 & window & window ; window pane ; glass pane\\
98 & rug & rug ; an area rug lying on the floor\\
\end{supertabular}

\Needspace{10\baselineskip}
\Needspace{24\baselineskip}\renewcommand{\arraystretch}{1.14}
\subsection{room1}
\tablecaption{room1 label mapping and actual prompts.}
\tablefirsthead{\toprule GT ID & Class & Queries\\\midrule}
\tablehead{\multicolumn{3}{l}{room1 (continued)}\\\toprule GT ID & Class & Queries\\\midrule}
\tabletail{\bottomrule}
\tablelasttail{\bottomrule}
\begin{supertabular}{@{}>{\centering\arraybackslash}p{.11\columnwidth}>{\centering\arraybackslash}p{.20\columnwidth}>{\raggedright\arraybackslash}p{\dimexpr.69\columnwidth-4\tabcolsep\relax}@{}}
3 & basket & basket ; a woven storage basket\\
7 & bed & bed ; a bed with a mattress\\
11 & blanket & blanket ; throw blanket\\
12 & blinds & blinds ; horizontal slatted window blinds\\
13 & book & book ; books\\
18 & cabinet & cabinet ; a cabinet with doors and drawers\\
26 & comforter & comforter ; a quilted bed cover on the mattress\\
31 & ceiling & ceiling ; room ceiling\\
37 & door & door ; a door panel in a doorway\\
40 & floor & floor ; room floor\\
44 & indoor-plant & indoor-plant ; potted plant\\
47 & lamp & lamp ; an indoor lamp or ceiling light fixture\\
54 & nightstand & nightstand ; a small bedside nightstand\\
56 & panel & panel ; a wall mounted thermostat control panel\\
59 & picture & picture ; framed picture\\
61 & pillow & pillow ; bed pillow\\
64 & plate & plate ; a flat round dinner plate\\
79 & switch & switch ; a wall mounted light switch\\
91 & vase & vase ; decorative vase\\
92 & vent & vent ; air vent\\
93 & wall & wall ; the vertical interior wall surface of the room\\
95 & wall-plug & wall-plug ; electrical outlet\\
97 & window & window ; glass window\\
98 & rug & rug ; area rug\\
\end{supertabular}

\Needspace{10\baselineskip}
\Needspace{14\baselineskip}
\subsection{room2}
\tablecaption{room2 label mapping and actual prompts.}
\tablefirsthead{\toprule GT ID & Class & Queries\\\midrule}
\tablehead{\multicolumn{3}{l}{room2 (continued)}\\\toprule GT ID & Class & Queries\\\midrule}
\tabletail{\bottomrule}
\tablelasttail{\bottomrule}
\begin{supertabular}{@{}>{\centering\arraybackslash}p{.11\columnwidth}>{\centering\arraybackslash}p{.20\columnwidth}>{\raggedright\arraybackslash}p{\dimexpr.69\columnwidth-4\tabcolsep\relax}@{}}
12 & blinds & blinds ; slatted blinds\\
14 & bottle & bottle ; small flowerpot\\
15 & box & box ; rectangular box\\
16 & bowl & bowl ; shallow decorative wooden bowl\\
20 & chair & chair ; desk chair\\
31 & ceiling & ceiling ; overhead ceiling\\
37 & door & door ; glass panel door\\
40 & floor & floor ; carpet flooring\\
44 & indoor-plant & indoor-plant ; plant leaves\\
47 & lamp & lamp ; light panel\\
64 & plate & plate ; long driftwood ornament\\
70 & sculpture & sculpture ; animal sculpture\\
71 & shelf & shelf ; shelving rack\\
79 & switch & switch ; electrical switch\\
80 & table & table ; dining table\\
91 & vase & vase ; round plant pot\\
92 & vent & vent ; ceiling ventilation panel\\
93 & wall & wall ; vertical wall surface\\
95 & wall-plug & wall-plug ; electrical socket\\
97 & window & window ; frosted glass window\\
98 & rug & rug ; patterned rug\\
\end{supertabular}

\Needspace{10\baselineskip}
\Needspace{24\baselineskip}\renewcommand{\arraystretch}{1.45}
\subsection{office0}
\tablecaption{office0 label mapping and actual prompts.}
\tablefirsthead{\toprule GT ID & Class & Queries\\\midrule}
\tablehead{\multicolumn{3}{l}{office0 (continued)}\\\toprule GT ID & Class & Queries\\\midrule}
\tabletail{\bottomrule}
\tablelasttail{\bottomrule}
\begin{supertabular}{@{}>{\centering\arraybackslash}p{.11\columnwidth}>{\centering\arraybackslash}p{.20\columnwidth}>{\raggedright\arraybackslash}p{\dimexpr.69\columnwidth-4\tabcolsep\relax}@{}}
10 & bin & bin ; trash can\\
12 & blinds & blinds ; rock print window shade\\
17 & camera & camera ; recessed camera module\\
20 & chair & chair ; a chair with a seat and backrest\\
22 & clock & clock ; digital clock\\
31 & ceiling & ceiling ; room ceiling\\
35 & desk-organizer & desk-organizer ; spiral bound flip notebook\\
37 & door & door ; wooden office door\\
40 & floor & floor ; the floor surface under the furniture\\
44 & indoor-plant & indoor-plant ; potted plant\\
47 & lamp & lamp ; desk task lamp\\
56 & panel & panel ; digital room controller\\
60 & pillar & pillar ; slender steel column\\
63 & plant-stand & plant-stand ; a tall rectangular planter for indoor plants\\
76 & sofa & sofa ; an upholstered couch with a backrest\\
79 & switch & switch ; wall light switch\\
80 & table & table ; a table with a flat top and legs\\
82 & tablet & tablet ; small touchscreen tablet\\
83 & tissue-paper & tissue-paper ; tissue\\
87 & tv-screen & tv-screen ; conference screen frame\\
92 & vent & vent ; ceiling cassette surround\\
93 & wall & wall ; the vertical interior wall surface of the room ; printed wall surface ; wall with landscape mural\\
95 & wall-plug & wall-plug ; electrical outlet\\
98 & rug & rug ; an area rug lying on the floor\\
\end{supertabular}

\Needspace{10\baselineskip}
\Needspace{11\baselineskip}\renewcommand{\arraystretch}{1.14}
\subsection{office1}
\tablecaption{office1 label mapping and actual prompts.}
\tablefirsthead{\toprule GT ID & Class & Queries\\\midrule}
\tablehead{\multicolumn{3}{l}{office1 (continued)}\\\toprule GT ID & Class & Queries\\\midrule}
\tabletail{\bottomrule}
\tablelasttail{\bottomrule}
\begin{supertabular}{@{}>{\centering\arraybackslash}p{.11\columnwidth}>{\centering\arraybackslash}p{.20\columnwidth}>{\raggedright\arraybackslash}p{\dimexpr.69\columnwidth-4\tabcolsep\relax}@{}}\shrinkheight{108pt}
10 & bin & bin ; a garbage can\\
11 & blanket & blanket ; rumpled knit throw\\
12 & blinds & blinds ; a dark roller curtain\\
14 & bottle & bottle ; trigger spray cleaner\\
20 & chair & chair ; black leather armchair\\
23 & cloth & cloth ; blue hanging towel\\
31 & ceiling & ceiling ; a black ceiling ; interior ceiling\\
34 & desk & desk ; a writing desk ; black curved desk surface supporting the monitor and tablet\\
35 & desk-organizer & desk-organizer ; desktop stationery set ; upright multicolored stationery rack with paper files and compartments\\
37 & door & door ; a door leaf\\
40 & floor & floor ; a indoor carpet surface\\
47 & lamp & lamp ; ceiling mounted light\\
52 & monitor & monitor ; a vertical desktop display ; upright monitor with a white housing\\
56 & panel & panel ; touch display terminal ; touchscreen console housing\\
60 & pillar & pillar ; brick pilaster ; projecting brick pier\\
61 & pillow & pillow ; dark throw pillow\\
79 & switch & switch ; a switch plate\\
80 & table & table ; white tabletop ; square metal table base\\
83 & tissue-paper & tissue-paper ; facial tissue box\\
92 & vent & vent ; a HVAC ceiling diffuser\\
93 & wall & wall ; flat brick wall surface\\
95 & wall-plug & wall-plug ; small white electrical power outlet mounted low on the wall\\
\end{supertabular}

\Needspace{10\baselineskip}
\Needspace{14\baselineskip}
\subsection{office2}
\tablecaption{office2 label mapping and actual prompts.}
\tablefirsthead{\toprule GT ID & Class & Queries\\\midrule}
\tablehead{\multicolumn{3}{l}{office2 (continued)}\\\toprule GT ID & Class & Queries\\\midrule}
\tabletail{\bottomrule}
\tablelasttail{\bottomrule}
\begin{supertabular}{@{}>{\centering\arraybackslash}p{.11\columnwidth}>{\centering\arraybackslash}p{.20\columnwidth}>{\raggedright\arraybackslash}p{\dimexpr.69\columnwidth-4\tabcolsep\relax}@{}}
10 & bin & bin ; trash can\\
14 & bottle & bottle ; plastic bottle\\
17 & camera & camera ; webcam\\
20 & chair & chair ; office chair\\
22 & clock & clock ; wall clock\\
29 & cushion & cushion ; throw pillow\\
31 & ceiling & ceiling ; room ceiling\\
37 & door & door ; room door\\
40 & floor & floor ; the floor surface under the furniture\\
47 & lamp & lamp ; an indoor lamp or ceiling light fixture\\
56 & panel & panel ; a small wall mounted thermostat control\\
76 & sofa & sofa ; an upholstered couch with a backrest\\
78 & stool & stool ; upholstered ottoman\\
80 & table & table ; furniture table\\
82 & tablet & tablet ; touchscreen tablet ; digital tablet\\
83 & tissue-paper & tissue-paper ; tissue box\\
87 & tv-screen & tv-screen ; computer monitor ; television screen\\
92 & vent & vent ; ceiling air vent\\
93 & wall & wall ; interior wall\\
95 & wall-plug & wall-plug ; electrical outlet\\
97 & window & window ; glass pane\cr
\end{supertabular}

\Needspace{10\baselineskip}
\renewcommand{\arraystretch}{1.35}
\subsection{office3}
\tablecaption{office3 label mapping and actual prompts.}
\tablefirsthead{\toprule GT ID & Class & Queries\\\midrule}
\tablehead{\multicolumn{3}{l}{office3 (continued)}\\\toprule GT ID & Class & Queries\\\midrule}
\tabletail{\bottomrule}
\tablelasttail{\bottomrule}
\begin{supertabular}{@{}>{\centering\arraybackslash}p{.11\columnwidth}>{\centering\arraybackslash}p{.20\columnwidth}>{\raggedright\arraybackslash}p{\dimexpr.69\columnwidth-4\tabcolsep\relax}@{}}
8 & bench & bench ; a long upholstered seating bench\\
10 & bin & bin ; trash can\\
12 & blinds & blinds ; roller blind\\
14 & bottle & bottle ; plastic bottle\\
15 & box & box ; small container\\
17 & camera & camera ; conference camera module\\
20 & chair & chair ; a chair with a seat and backrest\\
22 & clock & clock ; a round clock showing the time\\
29 & cushion & cushion ; a decorative pillow on a sofa\\
31 & ceiling & ceiling ; ceiling tiles\\
35 & desk-organizer & desk-organizer ; upright document holder ; upright white desktop calendar or document holder beside the tissue box\\
37 & door & door ; room door ; door with handle ; white metal door frame\\
40 & floor & floor ; room floor\\
47 & lamp & lamp ; an indoor lamp or ceiling light fixture\\
56 & panel & panel ; door handle and lock\\
62 & pipe & pipe ; vertical pipe\\
76 & sofa & sofa ; an upholstered couch with a backrest\\
79 & switch & switch ; a wall mounted light switch\\
80 & table & table ; furniture table\\
82 & tablet & tablet ; a small flat touchscreen tablet computer\\
83 & tissue-paper & tissue-paper ; a paper tissue sticking out of a tissue box ; tissue box\\
88 & tv-stand & tv-stand ; wheeled conference display\\
92 & vent & vent ; ceiling air diffuser ; HVAC vent ; recessed ceiling ventilation panel\\
93 & wall & wall ; the vertical interior wall surface of the room\\
95 & wall-plug & wall-plug ; power outlet ; wall socket\\
97 & window & window ; window pane ; glass pane\\
\end{supertabular}
\renewcommand{\arraystretch}{1.25}
\Needspace{10\baselineskip}
\subsection{office4}
\tablecaption{office4 label mapping and actual prompts.}
\tablefirsthead{\toprule GT ID & Class & Queries\\\midrule}
\tablehead{\multicolumn{3}{l}{office4 (continued)}\\\toprule GT ID & Class & Queries\\\midrule}
\tabletail{\bottomrule}
\tablelasttail{\bottomrule}
\begin{supertabular}{@{}>{\centering\arraybackslash}p{.11\columnwidth}>{\centering\arraybackslash}p{.20\columnwidth}>{\raggedright\arraybackslash}p{\dimexpr.69\columnwidth-4\tabcolsep\relax}@{}}
8 & bench & bench ; seating bench\\
10 & bin & bin ; trash can\\
17 & camera & camera ; inset conference camera\\
20 & chair & chair ; office chair\\
22 & clock & clock ; wall clock\\
31 & ceiling & ceiling ; room ceiling\\
37 & door & door ; white door rail and stile\\
40 & floor & floor ; room floor\\
47 & lamp & lamp ; light fixture\\
56 & panel & panel ; silver tablet bezel ; touchscreen outer casing\\
80 & table & table ; wooden tripod table\\
87 & tv-screen & tv-screen ; conference monitor ; video conferencing display ; large flat screen\\
92 & vent & vent ; ceiling ventilation grille ; ceiling air vent ; flat recessed square ventilation panel inside a raised ceiling border ; ceiling air outlet panel\\
93 & wall & wall ; vertical wall surface\\
95 & wall-plug & wall-plug ; a photo of a wall power receptacle\\
97 & window & window ; frosted glass partition\\
\end{supertabular}

\endgroup

\FloatBarrier

\bibliographystyle{IEEEtran}
\bibliography{refs}

@IEEEtranBSTCTL{shortnames, CTLuse_forced_etal="yes", CTLmax_names_forced_etal="6", CTLnames_show_etal="1"}

@article{atdom,
  author = {Yiwei Xu and Xiang Wang and Yifei Yu and Wentian Gan and Luca Morelli and Giulio Perda and Xin Wang and Zongqian Zhan and Fabio Remondino},
  title = {{A-TDOM}: Active {TDOM} via On-the-Fly {3DGS}},
  journal = {Int. J. Comput. Vis.},
  volume = {134}, number = {8}, note = {Art. no. 370},
  doi = {10.1007/s11263-026-02966-1},
  year = {2026}
}

@article{onthefly,
  author = {Zongqian Zhan and Yifei Yu and Rui Xia and Wentian Gan and Hong Xie and Giulio Perda and Luca Morelli and Fabio Remondino and Xin Wang},
  title = {{SfM} on-the-fly: A robust near real-time {SfM} for spatiotemporally disordered high-resolution imagery from multiple agents},
  journal = {ISPRS J. Photogramm. Remote Sens.},
  volume = {224}, pages = {202--221}, year = {2025},
  doi = {10.1016/j.isprsjprs.2025.04.002}
}

@article{3dgs,
  author = {Bernhard Kerbl and Georgios Kopanas and Thomas Leimk{\"u}hler and George Drettakis},
  title = {{3D} {Gaussian} Splatting for Real-Time Radiance Field Rendering},
  journal = {ACM Trans. Graph.},
  volume = {42}, number = {4}, pages = {1--14}, note = {Art. no. 139}, year = {2023},
  doi = {10.1145/3592433}
}

@inproceedings{i3dgs,
  author = {Andreas Meuleman and Linus Franke and Boris Zhestiankin and Camille Montemagni and George Drettakis},
  title = {Immediate {3D} {Gaussian} Splat Reconstruction of Unordered Input with Global Consistency},
  booktitle = {ACM SIGGRAPH Conference Papers}, year = {2026},
  note = {Art. no. 188}, doi = {10.1145/3799902.3811167}
}

@inproceedings{sam3,
  author = {Nicolas Carion and Laura Gustafson and Yuan-Ting Hu and Shoubhik Debnath and Ronghang Hu and Didac Suris Coll-Vinent and Chaitanya Ryali and Kalyan Vasudev Alwala and Haitham Khedr and Andrew Huang and Jie Lei and Tengyu Ma and Baishan Guo and Arpit Kalla and Markus Marks and Joseph Greer and Meng Wang and Peize Sun and Roman R{\"a}dle and Triantafyllos Afouras and Effrosyni Mavroudi and Katherine Xu and Tsung-Han Wu and Yu Zhou and Liliane Momeni and Rishi Hazra and Shuangrui Ding and Sagar Vaze and Francois Porcher and Feng Li and Siyuan Li and Aishwarya Kamath and Ho Kei Cheng and Piotr Dollar and Nikhila Ravi and Kate Saenko and Pengchuan Zhang and Christoph Feichtenhofer},
  title = {{SAM 3}: Segment Anything with Concepts},
  booktitle = {Proc. {ICLR}},
  year = {2026}
}

@article{procsam3,
  author = {Yanghui Song and Nanqing Liu and Haonan Yin and Yingjie Gao and Chengfu Yang and Qi Ming},
  title = {Prompt-Calibrated {SAM 3} for Open-Vocabulary Remote-Sensing Semantic Segmentation},
  journal = {IEEE Geosci. Remote Sens. Lett.},
  volume = {23}, note = {Art. no. 6015205}, year = {2026},
  doi = {10.1109/LGRS.2026.3713378}
}

@article{segearthov3,
  author = {Kaiyu Li and Shengqi Zhang and Yujie Wang and Yupeng Deng and Zhi Wang and Deyu Meng and Xiangyong Cao},
  title = {{SegEarth-OV3}: Exploring {SAM 3} for Open-Vocabulary Semantic Segmentation in Remote Sensing Images},
  journal = {arXiv:2512.08730}, year = {2025}
}

@inproceedings{css,
  author = {Joey Wilson and Marcelino Almeida and Min Sun and Sachit Mahajan and Maani Ghaffari and Parker Ewen and Omid Ghasemalizadeh and Cheng-Hao Kuo and Arnie Sen},
  title = {Modeling Uncertainty in {3D} {Gaussian} Splatting through {Continuous Semantic Splatting}},
  booktitle = {Proc. {ICRA}},
  pages = {3284--3290}, year = {2025},
  doi = {10.1109/ICRA55743.2025.11128341}
}

@inproceedings{opengsslam,
  author = {Dianyi Yang and Yu Gao and Xihan Wang and Yufeng Yue and Yi Yang and Mengyin Fu},
  title = {{OpenGS-SLAM}: Open-Set Dense Semantic {SLAM} with {3D} {Gaussian} Splatting for Object-Level Scene Understanding},
  booktitle = {Proc. {ICRA}},
  pages = {8486--8492}, year = {2025},
  doi = {10.1109/ICRA55743.2025.11127983}
}

@inproceedings{feature3dgs,
  author = {Shijie Zhou and Haoran Chang and Sicheng Jiang and Zhiwen Fan and Zehao Zhu and Dejia Xu and Pradyumna Chari and Suya You and Zhangyang Wang and Achuta Kadambi},
  title = {Feature {3DGS}: Supercharging {3D Gaussian Splatting} to Enable Distilled Feature Fields},
  booktitle = {Proc. {CVPR}},
  pages = {21676--21685}, year = {2024}
}

@article{semanticgaussians,
  author = {Jun Guo and Xiaojian Ma and Yue Fan and Huaping Liu and Qing Li},
  title = {Semantic {Gaussians}: Open-Vocabulary Scene Understanding With {3D Gaussian Splatting}},
  journal = {IEEE Trans. Circuits Syst. Video Technol.},
  volume = {36},
  number = {7},
  pages = {9265--9277},
  year = {2026},
  doi = {10.1109/TCSVT.2026.3675320}
}

@inproceedings{gaussiangrouping,
  author = {Mingqiao Ye and Martin Danelljan and Fisher Yu and Lei Ke},
  title = {{Gaussian Grouping}: Segment and Edit Anything in {3D} Scenes},
  booktitle = {Proc. {ECCV}},
  pages = {162--179},
  year = {2024},
  doi = {10.1007/978-3-031-73397-0_10}
}

@article{replica,
  author = {Straub, Julian and Whelan, Thomas and Ma, Lingni and Chen, Yufan and Wijmans, Erik and Green, Simon and Engel, Jakob J. and Mur-Artal, Raul and Ren, Carl and Verma, Shobhit and Clarkson, Anton and Yan, Mingfei and Budge, Brian and Yan, Yajie and Pan, Xiaqing and Yon, June and Zou, Yuyang and Leon, Kimberly and Carter, Nigel and Briales, Jesus and Gillingham, Tyler and Mueggler, Elias and Pesqueira, Luis and Savva, Manolis and Batra, Dhruv and Strasdat, Hauke M. and De Nardi, Renzo and Goesele, Michael and Lovegrove, Steven and Newcombe, Richard},
  title = {The {Replica} Dataset: A Digital Replica of Indoor Spaces},
  journal = {arXiv:1906.05797}, year = {2019}
}

@inproceedings{sgsslam,
  author = {Mingrui Li and Shuhong Liu and Heng Zhou and Guohao Zhu and Na Cheng and Tianchen Deng and Hongyu Wang},
  title = {{SGS-SLAM}: Semantic {Gaussian} Splatting for Neural Dense {SLAM}},
  booktitle = {Proc. {ECCV}},
  pages = {163--179}, year = {2024}, doi = {10.1007/978-3-031-72751-1_10}
}

@inproceedings{udd,
  author = {Yu Chen and Yao Wang and Peng Lu and Yisong Chen and Guoping Wang},
  title = {Large-Scale Structure from Motion with Semantic Constraints of Aerial Images},
  booktitle = {Proc. {PRCV}},
  pages = {347--359}, year = {2018}
}

@inproceedings{uavscenes,
  author = {Sijie Wang and Siqi Li and Yawei Zhang and Shangshu Yu and Shenghai Yuan and Rui She and Quanjiang Guo and Jinxuan Zheng and Ong Kang Howe and Leonrich Chandra and Shrivarshann Srijeyan and Aditya Sivadas and Toshan Aggarwal and Heyuan Liu and Hongming Zhang and Chujie Chen and Junyu Jiang and Lihua Xie and Wee Peng Tay},
  title = {{UAVScenes}: A Multi-Modal Dataset for {UAVs}},
  booktitle = {Proc. {ICCV}},
  pages = {28946--28958}, year = {2025}
}

@article{openmonogs,
  author = {Jisang Yoo and Gyeongjin Kang and Hyun-kyu Ko and Hyeonwoo Yu and Eunbyung Park},
  title = {{OpenMonoGS-SLAM}: Monocular {Gaussian} Splatting {SLAM} with Open-set Semantics},
  journal = {arXiv:2512.08625}, year = {2025}
}

@article{ontheflygs,
  author = {Yiwei Xu and Yifei Yu and Wentian Gan and Tengfei Wang and Zongqian Zhan and Hao Cheng and Xin Wang},
  title = {{Gaussian} On-the-Fly Splatting: A Progressive Framework for Robust Near Real-Time {3DGS} Optimization},
  journal = {IEEE Robot. Autom. Lett.},
  volume = {11}, number = {1}, pages = {426--433}, year = {2026},
  doi = {10.1109/LRA.2025.3632729}
}

@article{ontheflynvs,
  author = {Andreas Meuleman and Ishaan Shah and Alexandre Lanvin and Bernhard Kerbl and George Drettakis},
  title = {On-the-fly Reconstruction for Large-Scale Novel View Synthesis from Unposed Images},
  journal = {ACM Trans. Graph.}, volume = {44}, number = {4},
  pages = {1--14}, year = {2025}, doi = {10.1145/3730913}
}

@inproceedings{hierslam,
  author = {Boying Li and Zhixi Cai and Yuan-Fang Li and Ian Reid and Hamid Rezatofighi},
  title = {{Hier-SLAM}: Scaling-Up Semantics in {SLAM} with a Hierarchically Categorical {Gaussian} Splatting},
  booktitle = {Proc. {ICRA}},
  pages = {9748--9754}, year = {2025}, doi = {10.1109/ICRA55743.2025.11127775}
}

@inproceedings{dnsslam,
  author = {Kunyi Li and Michael Niemeyer and Nassir Navab and Federico Tombari},
  title = {{DNS-SLAM}: Dense Neural Semantic-Informed {SLAM}},
  booktitle = {Proc. {IROS}},
  pages = {7839--7846}, year = {2024}, doi = {10.1109/IROS58592.2024.10803056}
}

@inproceedings{snislam,
  author = {Siting Zhu and Guangming Wang and Hermann Blum and Jiuming Liu and Liang Song and Marc Pollefeys and Hesheng Wang},
  title = {{SNI-SLAM}: Semantic Neural Implicit {SLAM}},
  booktitle = {Proc. {CVPR}},
  pages = {21167--21177}, year = {2024}, doi = {10.1109/CVPR52733.2024.02000}
}

@inproceedings{marques2024overconfidence,
  author    = {Joao Marcos Correia Marques and
               Albert J. Zhai and
               Shenlong Wang and
               Kris Hauser},
  title     = {On the Overconfidence Problem in
               Semantic {3D} Mapping},
  booktitle = {Proc. IEEE Int. Conf. Robot.
               Autom. (ICRA)},
  year      = {2024},
  pages     = {11095--11102},
  doi       = {10.1109/ICRA57147.2024.10611306}
}

@article{bedoi,
  author={H. Zhan and Y. F. Yu and Y. W. Xu and Q. B. Hou and R. Xia and X. Wang and Y. Feng and Z. Q. Zhan and M. L. Li and M. Gruber and R. H{\"a}nsch and C. Heipke},
  title={{BeDOI}: Benchmarks for determining overlapping images with photogrammetric information},
  journal={Int. Arch. Photogramm. Remote Sens. Spatial Inf. Sci.},
  volume={XLVIII-1/W2-2023}, pages={1685--1692}, year={2023},
  doi={10.5194/isprs-archives-XLVIII-1-W2-2023-1685-2023}
}

@inproceedings{map2dfusion,
  author = {Shuhui Bu and Yong Zhao and Gang Wan and Zhenbao Liu},
  title = {{Map2DFusion}: Real-time incremental {UAV} image mosaicing based on monocular {SLAM}},
  booktitle = {Proc. IEEE/RSJ Int. Conf. Intell. Robots Syst. (IROS)},
  pages = {4564--4571},
  year = {2016},
  doi = {10.1109/IROS.2016.7759672}
}

@article{torthopp,
 author={Xiang Wang and Xin Wang and Zongqian Zhan},
 title={{Tortho-Gaussian++}: Suppressing Geometric Drift and Floaters for Robust Gravity-Aligned {TDOM} Generation in Large-Scale Aerial Scenes},
 journal={arXiv:2611.33905},year={2026}
}
\end{document}